\documentclass[preprint]{article} 
\usepackage{aaai2027}  
\usepackage[hyphens]{url}  
\usepackage{graphicx} 
\usepackage{natbib}  
\usepackage{caption} 
\usepackage{algorithm}
\usepackage{algpseudocode}
\usepackage{amsmath}
\usepackage{amssymb}
\usepackage{booktabs}
\usepackage{multirow}
\usepackage{amssymb}
\usepackage[table]{xcolor}
\usepackage{makecell}
\usepackage{array}
\usepackage{hhline}
\definecolor{meanbg}{gray}{0.96}

\usepackage{newfloat}
\usepackage{listings}
\DeclareCaptionStyle{ruled}{labelfont=normalfont,labelsep=colon,strut=off} 
\floatstyle{ruled}
\newfloat{listing}{tb}{lst}{}
\floatname{listing}{Listing}

\usepackage{booktabs}

\title{PaCoLA: Guiding Low-Rank Adaptation with Paired-Prototype Completion for Visual Recognition with Missing Modalities}

\author{
    Yuqi Ji\textsuperscript{\rm 1},
    Junjie Ke\textsuperscript{\rm 2},
    Kaifan Zhang\textsuperscript{\rm 1},
    Jun Liu\textsuperscript{\rm 1},\\
    Bo Han\textsuperscript{\rm 3},
    Lihuo He\textsuperscript{\rm 1}\corresponding,
    Yu Zheng\textsuperscript{\rm 4},
    Jie Li\textsuperscript{\rm 1},
    Sicheng Zhao\textsuperscript{\rm 5}
}

\affiliations{
    \textsuperscript{\rm 1} School of Electronic Engineering, Xidian University, Xi'an 710071, China,\\
    \textsuperscript{\rm 2} School of Software, Tsinghua University, Beijing 100084, China,\\
    \textsuperscript{\rm 3} Research Center for Generalized Functional Safety, Songshan Laboratory, Zhengzhou 450000, China,\\
    \textsuperscript{\rm 4} School of Cyber Engineering, Xidian University, Xi'an 710071, China,\\
    \textsuperscript{\rm 5} Department of Psychological and Cognitive Sciences, Tsinghua University, Beijing 100084, China,\\
    jyq@stu.xidian.edu.cn, lhhe@mail.xidian.edu.cn
}

\begin{document}

\maketitle

\begin{abstract}
Pretrained vision-language models (VLMs) align images and text within a shared feature space to exploit complementary cues, yet their downstream recognition performance degrades under missing-modality conditions in real-world scenarios. Although existing methods encode cross-modal knowledge into shared reconstruction or adaptation parameters, they rarely retain paired correspondences from complete-modality samples for sample-adaptive recovery. To address this limitation, we propose PaCoLA, a low-rank adaptation framework that leverages paired prototypes for missing-modality recognition. The Complete-to-Missing Prototype Bank (C2MPB) first clusters complete-modality samples into paired visual–textual prototypes to preserve diverse local correspondences. The missing-modality samples then retrieve relevant prototype pairs and aggregate their counterpart prototypes for sample-adaptive modality completion. To preserve recognition consistency after modality completion, Counterfactual Modality Calibration (CMC) constructs artificial missing cases and calibrates their completed predictions through original-prediction consistency and ground-truth supervision. Shared-Specific Branch Decoupling (SSBD) further leverages retrieval similarities to promote semantic compactness in modality-shared responses while decoupling them from modality-specific ones, clarifying branch roles and enabling more effective use of the low-rank adaptation space. Extensive experiments on three representative datasets under diverse missing-modality settings demonstrate the effectiveness of PaCoLA. The code is available at \textbf{https://github.com/Jandsome/PaCoLA}.
\end{abstract}

\section{Introduction}
Pretrained vision-language models (VLMs) have demonstrated remarkable capabilities across visual recognition~\cite{wei2023iclip}, cross-modal retrieval~\cite{ma2022eiclip}, image-text reasoning~\cite{basu2024distilling,jiang2024comclip}, and multimodal understanding~\cite{kim2024extending}. Representative models such as CLIP~\cite{radford2021learning}, ALIGN~\cite{jia2021scaling}, BLIP-2~\cite{li2023blip2}, and InternVL~\cite{chen2024internvl} learn transferable cross-modal representations from large collections of paired image-text data. In practice, however, visual and textual inputs are not always jointly available because of acquisition failures, privacy restrictions, and incomplete annotations~\cite{ma2022multimodal,hu2024deep}. When missing-modality samples are involved in VLM training, cross-modal complementarity is weakened and substantially degrades downstream visual recognition performance. Conventional methods improve missing-modality robustness through representation alignment~\cite{wang2023multi,zhang2023learning}, multimodal fusion~\cite{ma2022multimodal}, and feature reconstruction~\cite{ma2021smil,woo2023towards,zhao2021missing}. Parameter-efficient fine-tuning (PEFT) methods adapt pretrained VLMs with missing-aware prompts~\cite{lee2023multimodal,hu2024deep,zhang2025synergistic,zhao2025enhancing}. Beyond prompt tuning, MoRA~\cite{zhao2026mora} introduces modality-shared and modality-specific low-rank branches to model cross-modal interaction.

\begin{figure}[!t]
	\centering
	\includegraphics[width=\linewidth]{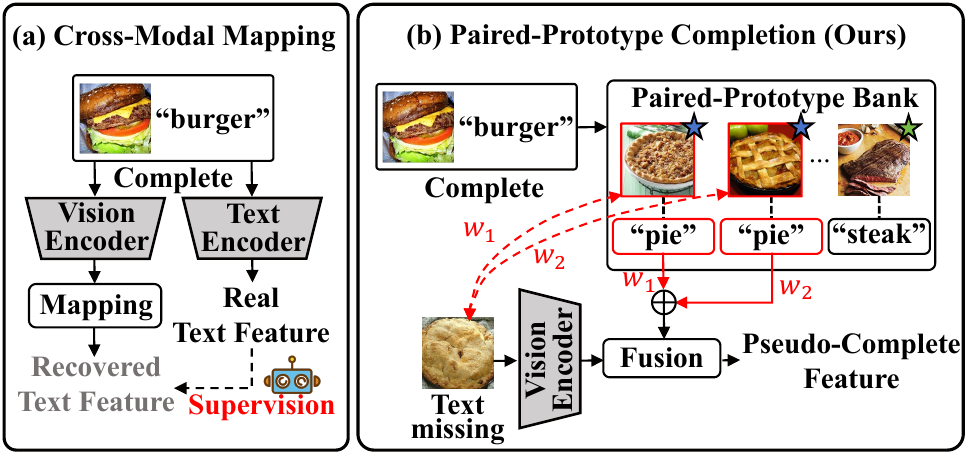}
    \caption{
    (a) Complete-modality samples supervise a cross-modal mapping for missing-feature recovery. (b) Our method organizes them into paired prototypes and aggregates relevant counterpart prototypes for missing-feature recovery.
    }
    \label{fig:difference}
\end{figure}

Despite these advances, adapting VLMs to visual recognition with missing modalities still faces two challenges. First, existing methods typically use complete-modality samples to learn a cross-modal mapping~\cite{ma2021smil,woo2023towards,zhao2021missing}, rather than retaining their visual-textual correspondence as references for individual missing-modality samples. As shown in Fig. \ref{fig:difference} (a), cross-modal mapping methods encode paired relations into a global mapping, which may overlook local correspondence under intra-class variation. Second, structural separation alone is insufficient to establish distinct semantic roles for the modality-shared and modality-specific branches. Without explicit constraints, the shared branch may capture modality-dependent information~\cite{hazarika2020misa}, while the two branches may converge toward overlapping discriminative directions, limiting the effective utilization of the low-rank adaptation space.

To address these challenges, we propose PaCoLA, which guides low-rank adaptation with paired-prototype completion for visual recognition with missing modalities. PaCoLA retains a frozen CLIP backbone and optimizes only the inserted low-rank adaptation modules and classification head. As shown in Fig. \ref{fig:difference} (b), PaCoLA uses the Complete-to-Missing Prototype Bank (C2MPB) to fully organize complete-modality samples into local prototype pairs. Each missing-modality sample retrieves relevant pairs through its available modality and aggregates their counterpart prototypes to estimate the missing features. The resulting pseudo-complete features allow missing-modality samples to adaptively recover missing semantics from references matched to their available modality. Since retrieval similarity alone cannot verify whether the pseudo-complete features preserve the complete-modality recognition behavior, Counterfactual Modality Calibration (CMC) artificially masks complete-modality samples and calibrates their completed predictions using the original predictions and ground-truth labels. The retrieval similarities further provide semantic reliability for Shared-Specific Branch Decoupling (SSBD). SSBD combines complete-modality samples with reliability-weighted missing-modality samples to promote class-wise compactness of modality-shared responses, while response separation reduces their directional overlap with modality-specific responses. During inference, the auxiliary prediction produced from the pseudo-complete features is fused with the main prediction, transferring recovered missing-modality semantics into the final decision.

Extensive experiments on MM-IMDb~\cite{arevalo2017gated}, Food-101~\cite{wang2015recipe}, and Hateful Memes~\cite{kiela2020hateful} show that PaCoLA achieves the best performance among the compared PEFT methods across all 27 evaluated missing-modality settings, with maximum improvements of 2.41 F1-Macro, 0.92 Accuracy, and 1.98 AUROC points, respectively.

Our main contributions are summarized as follows:
\begin{itemize}
    \item We propose PaCoLA, which retrieves paired prototypes from complete-modality samples through the available modality for sample-adaptive completion and calibrates resulting predictions to preserve recognition consistency.
    
    \item PaCoLA strengthens intra-class semantic consistency in the modality-shared branch while decoupling it from the modality-specific branch, promoting stable shared semantics and reducing redundancy in the low-rank space.
    
    \item Extensive experiments on three image-text benchmarks demonstrate that PaCoLA achieves the best performance among the compared PEFT methods across all missing-modality settings.
\end{itemize}

\section{Related Work}

\subsection{Multimodal Learning With Missing Modalities}
Multimodal models exploit complementary information across modalities but often degrade when some inputs are unavailable in practice~\cite{li2024multimodal}. Early studies focus on robust representation learning and feature reconstruction. ShaSpec~\cite{wang2023multi} employs auxiliary distribution alignment to accommodate missing inputs. UMI~\cite{zhang2023learning} maps heterogeneous modalities into a common interaction space. Reconstruction-based methods~\cite{woo2023towards,zhao2021missing} learn cross-modal mappings to estimate missing representations. Recent studies adapt pretrained vision-language models through prompt learning. MMP~\cite{lee2023multimodal} introduces missing-aware prompts to encode different modality-availability conditions. Following this direction, DCP~\cite{hu2024deep} strengthens the correlations between deep prompts and multimodal features. SyP~\cite{zhang2025synergistic} introduces input-dependent prompts to accommodate varying missing patterns. Despite these advances, these methods do not explicitly retain paired correspondences from complete-modality samples as references for sample-adaptive recovery. Our method instead organizes complete-modality samples into prototype pairs, enabling modality completion that accounts for intra-class variations.

\subsection{Parameter-Efficient Fine-Tuning}
Parameter-efficient fine-tuning (PEFT) adapts pretrained models by optimizing a small set of parameters while keeping the backbone frozen. Early PEFT methods~\cite{houlsby2019parameter,pfeiffer2020adapterhub,zaken2022bitfit,hu2022lora} reduce trainable parameters through lightweight modules and restricted parameter updates. Recent LoRA variants~\cite{zhang2023adaptive,liu2024dora,shen2024multimodal} improve parameter allocation and extend low-rank updates to multimodal adaptation. For vision-language models, CoOp~\cite{zhou2022learning} learns continuous textual prompts to adapt CLIP to downstream tasks. MaPLe~\cite{khattak2023maple} extends this paradigm with coupled prompts across the vision and language branches, while DePT~\cite{zhang2024dept} improves prompt transferability by mitigating base-specific bias. More recently, MoRA~\cite{zhao2026mora} introduces modality-shared and modality-specific branches for missing-modality recognition. However, structural separation alone does not explicitly constrain their semantic roles under varying modality availability. Our method explicitly constrains the two branches to promote stable shared semantics and reduce branch redundancy in the low-rank space.

\section{Methodology}
\label{sec:method}

\begin{figure*}[t]
    \centering
    \includegraphics[width=\textwidth]{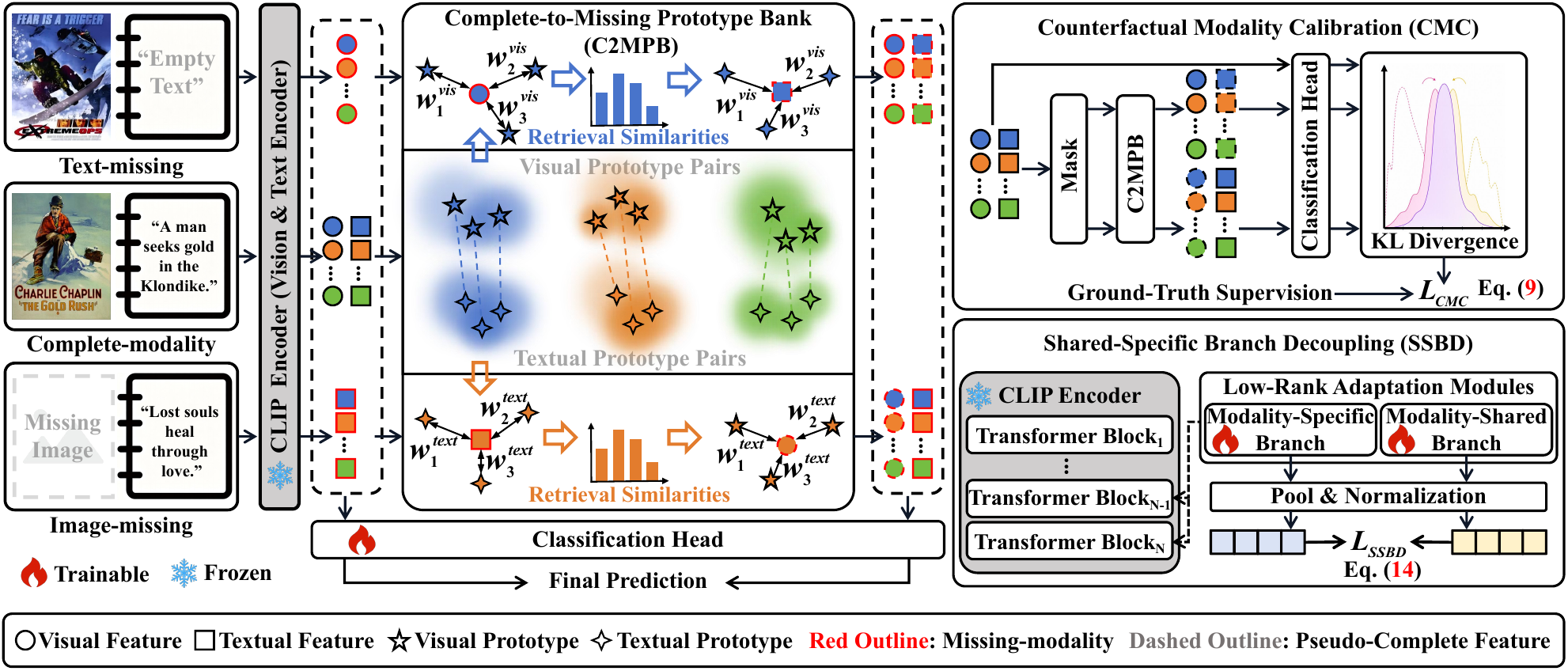}
    \caption{
    Overview of the proposed PaCoLA. C2MPB retrieves prototype pairs using the available modality for missing-modality completion. CMC calibrates the completion via counterfactual consistency on complete-modality samples. SSBD regularizes the modality-shared and modality-specific responses of the low-rank adaptation modules.
    }
    \label{fig:pipeline}
\end{figure*}

\subsection{Problem Formulation and Overview}
\label{sec:overview}

We consider image-text classification under missing-modality training and inference. 
Given an image-text dataset $\mathcal{D}=\{(v_i,t_i,y_i)\}_{i=1}^{N}$, 
where $v_i$ and $t_i$ denote the image and text inputs, respectively, 
and $y_i$ denotes the label vector over $C$ classes. With $\eta$ denoting the overall missing ratio, the dataset is partitioned by modality availability into the complete-modality subset $\mathcal{D}^{o}$, the text-missing subset $\mathcal{D}^{v}$, and the image-missing subset $\mathcal{D}^{t}$.
After representing missing texts in $\mathcal{D}^{v}$ with the empty text input $t_{\emptyset}$ and missing images in $\mathcal{D}^{t}$ with the image placeholder $v_{\emptyset}$, all samples are converted into a unified input $\tilde{\mathcal{D}}_{\eta}=\{(\tilde{v}_i,\tilde{t}_i,y_i)\}_{i=1}^{N}$.

We adopt CLIP~\cite{radford2021learning} as the frozen vision-language backbone, with vision encoder $\Psi_{\mathrm{vis}}$ and text encoder $\Psi_{\mathrm{text}}$. 
Only the inserted low-rank adaptation modules and the classification head $\Phi$ are optimized. These low-rank modules are organized into modality-shared and modality-specific branches to capture shared semantics and modality-dependent information, respectively.

For $(\tilde{v}_i,\tilde{t}_i,y_i)\in\tilde{\mathcal{D}}_{\eta}$, we denote the encoded visual and textual features as $\tilde{f}_i^{\mathrm{vis}}$ and $\tilde{f}_i^{\mathrm{text}}$, respectively. 
The main prediction is obtained by
\begin{equation}
\hat{y}_i
=
\Phi
\left(
\tilde{f}_i^{\mathrm{vis}},
\tilde{f}_i^{\mathrm{text}}
\right),
\end{equation}
where $\hat{y}_i\in\mathbb{R}^{C}$ denotes the predicted class distribution after the output activation. The classification loss is
\begin{equation}
\mathcal{L}_{\mathrm{cls}}
=
-\frac{1}{N}
\sum_{i=1}^{N}
y_i^{\top}
\log
\left(
\hat{y}_i
\right).
\end{equation}

The overall framework of PaCoLA is illustrated in Fig.~\ref{fig:pipeline}. It retains the main prediction path and introduces C2MPB for sample-adaptive semantic completion, CMC for auxiliary-prediction calibration, and SSBD for reliability-guided branch decoupling.

\subsection{Complete-to-Missing Prototype Bank}
\label{sec:c2mpb}

Existing parameter-efficient fine-tuning (PEFT) methods mainly encode cross-modal knowledge into shared parameters rather than preserve paired correspondences from complete-modality samples~\cite{lee2023multimodal,zhao2026mora}. To preserve these correspondences as sample-adaptive completion references, we construct Complete-to-Missing Prototype Bank (C2MPB) from $\mathcal{D}^{o}$.
Specifically, within each class $c$, we concatenate the visual and textual features 
$(f_i^{\mathrm{vis},o}, f_i^{\mathrm{text},o})$ extracted from $\mathcal{D}^{o}$ and perform K-means to construct $K$ local clusters $\{\mathcal{G}_{c,k}\}_{k=1}^{K}$.
The features within each cluster are then averaged modality-wise to form a prototype pair:
\begin{equation}
(m_{c,k}^{\mathrm{vis}},m_{c,k}^{\mathrm{text}})
=
\frac{1}{|\mathcal{G}_{c,k}|}
\sum_{i\in\mathcal{G}_{c,k}}
\left(
f_i^{\mathrm{vis},o},
f_i^{\mathrm{text},o}
\right).
\end{equation}
All these prototype pairs are collected to form the C2MPB:
\begin{equation}
\mathcal{M}
=
\{(m_{c,k}^{\mathrm{vis}},m_{c,k}^{\mathrm{text}})\mid c=1,\ldots,C,\ k=1,\ldots,K\}.
\end{equation}

Since each prototype pair preserves visual-textual correspondence within a local sample cluster, the available modality can retrieve matched pairs and use the counterpart prototypes as feature-level references for completion. Accordingly, for text-missing samples from $\mathcal{D}^{v}$ and image-missing samples from $\mathcal{D}^{t}$, the retrieval similarities are computed as
\begin{equation}
w_{i,c,k}^{\mathrm{vis}}
=
\cos
\left(
f_i^{\mathrm{vis},v},
m_{c,k}^{\mathrm{vis}}
\right),
w_{i,c,k}^{\mathrm{text}}
=
\cos
\left(
f_i^{\mathrm{text},t},
m_{c,k}^{\mathrm{text}}
\right).
\end{equation}

Based on the retrieval similarities, we select the top-$S$ prototype pairs from all $C\times K$ pairs using the available modality and denote the selected set as $\mathcal{S}_{i}^{\mathrm{vis}/\mathrm{text}}$.
The missing-modality feature is then estimated by aggregating the counterpart prototypes:
\begin{equation}
\begin{aligned}
\hat{f}_i^{\mathrm{text}}
&=
\sum_{(c,k)\in\mathcal{S}_i^{\mathrm{vis}}}
\operatorname{Softmax}
\left(
w_{i,c,k}^{\mathrm{vis}}
\right)
m_{c,k}^{\mathrm{text}},\\
\hat{f}_i^{\mathrm{vis}}
&=
\sum_{(c,k)\in\mathcal{S}_i^{\mathrm{text}}}
\operatorname{Softmax}
\left(
w_{i,c,k}^{\mathrm{text}}
\right)
m_{c,k}^{\mathrm{vis}}.
\end{aligned}
\end{equation}

With these estimated features, samples in $\mathcal{D}^{v}$ and $\mathcal{D}^{t}$ form pseudo-complete features 
$(f_i^{\mathrm{vis},v},\hat{f}_i^{\mathrm{text}})$ and 
$(\hat{f}_i^{\mathrm{vis}},f_i^{\mathrm{text},t})$, which yield auxiliary predictions $\hat{y}_i^{v}$ and $\hat{y}_i^{t}$, respectively.

\subsection{Counterfactual Modality Calibration}
\label{sec:cmc}

Although C2MPB produces auxiliary predictions, it provides no explicit constraint for preserving the recognition behavior of complete-modality samples.
We therefore introduce Counterfactual Modality Calibration (CMC), 
which creates artificial missing cases from complete-modality samples and uses their original predictions as calibration targets.

For complete-modality samples from $\mathcal{D}^{o}$, the prediction is
\begin{equation}
\hat{y}_i^{o}
=
\Phi
\left(
f_i^{\mathrm{vis},o},
f_i^{\mathrm{text},o}
\right),
\end{equation}
where $\hat{y}_i^{o}$ serves as the complete-modality reference for calibrating modality completion. Subsequently, we construct two artificial missing cases by masking either the textual or the visual modality. C2MPB is then used to estimate the masked feature, yielding two counterfactual joint features:
$(f_i^{\mathrm{vis},o},\hat{f}_i^{\mathrm{text}})$ and 
$(\hat{f}_i^{\mathrm{vis}},f_i^{\mathrm{text},o})$.
Their counterfactual predictions are computed as

\begin{equation}
\hat{y}_i^{o|\mathrm{vis}}
=
\Phi
\left(
f_i^{\mathrm{vis},o},
\hat{f}_i^{\mathrm{text}}
\right),
\hat{y}_i^{o|\mathrm{text}}
=
\Phi
\left(
\hat{f}_i^{\mathrm{vis}},
f_i^{\mathrm{text},o}
\right).
\end{equation}

To make these counterfactual predictions preserve the recognition behavior of the complete-modality samples, we detach the original prediction $\hat{y}_i^{o}$ as a fixed consistency target and use the ground-truth label $y_i^{o}$ to supervise the counterfactual predictions. The CMC loss is then formulated as
\begin{equation}
\begin{aligned}
\mathcal{L}_{\mathrm{CMC}}
=
&
\frac{1}{|\mathcal{D}^{o}|}
\sum_{i\in\mathcal{D}^{o}}
\Big[
\mathrm{KL}
\left(
\hat{y}_i^{o}
\|
\hat{y}_i^{o|\mathrm{vis}}
\right)
+
\mathrm{KL}
\left(
\hat{y}_i^{o}
\|
\hat{y}_i^{o|\mathrm{text}}
\right)
\\
&+
\lambda_y
\left(
\mathrm{CE}
\left(
y_i^{o},
\hat{y}_i^{o|\mathrm{vis}}
\right)
+
\mathrm{CE}
\left(
y_i^{o},
\hat{y}_i^{o|\mathrm{text}}
\right)
\right)
\Big].
\end{aligned}
\end{equation}
where $\mathrm{KL}$ denotes the Kullback--Leibler divergence~\cite{kullback1951information} for prediction consistency, 
$\mathrm{CE}$ denotes the cross-entropy loss for label supervision, 
and $\lambda_y$ controls the contribution of the label-supervision term.

CMC guides the auxiliary predictions to preserve the recognition behavior of complete-modality samples, thereby improving the reliability of modality completion.

\subsection{Shared-Specific Branch Decoupling}

Prior missing-modality methods~\cite{wang2023multi,zhao2026mora} introduce shared and specific branches to balance cross-modal interaction and modality-specific information. However, without explicit semantic constraints across different modality-availability conditions, the shared branch may absorb modality-dependent information~\cite{hazarika2020misa}. In our framework, C2MPB and CMC supervise auxiliary predictions from completed representations without enforcing distinct roles for the two branches. We therefore introduce Shared-Specific Branch Decoupling (SSBD), which weights missing-modality samples using semantic reliability derived from C2MPB retrieval similarities. Higher reliability indicates better alignment with the retrieved paired prototypes, making their counterparts more credible for shared-semantic recovery~\cite{snell2017prototypical,tan2023partial,zhu2025endogenous}. SSBD combines complete-modality and weighted missing-modality samples to stabilize the modality-shared branch, preserve modality-dependent information in the modality-specific branch, and reduce directional overlap between them in the low-rank space.
 
Given the selected sets of prototype pairs $\mathcal{S}_{i}^{\mathrm{vis}/\mathrm{text}}$, we respectively define the semantic reliability $\gamma_i^{v}$ and $\gamma_i^{t}$ for missing-modality samples from $\mathcal{D}^{v}$ and $\mathcal{D}^{t}$ as
\begin{align}
\gamma_i^{v}
&=
\sum_{(c,k)\in \mathcal{S}_i^{\mathrm{vis}}}
\operatorname{Softmax}
\left(
w_{i,c,k}^{\mathrm{vis}}
\right)
\frac{1+w_{i,c,k}^{\mathrm{vis}}}{2},
\nonumber\\
\gamma_i^{t}
&=
\sum_{(c,k)\in \mathcal{S}_i^{\mathrm{text}}}
\operatorname{Softmax}
\left(
w_{i,c,k}^{\mathrm{text}}
\right)
\frac{1+w_{i,c,k}^{\mathrm{text}}}{2}.
\end{align}
Since complete-modality samples in $\mathcal{D}^{o}$ contain both modalities, their semantic reliability is set to $\gamma_i^{o}=1$.

We insert low-rank adaptation modules into the attention projections of the last $L$ Transformer blocks in both encoders. Each module contains a modality-shared branch and a modality-specific branch. At the $l$-th adapted Transformer block, their outputs are pooled and normalized as the modality-shared response $p_{i,l}$ and modality-specific response $q_{i,l}$, respectively. Responses from both modalities are used for complete-modality samples, whereas only the available-modality response is used for missing-modality samples.
To organize the modality-shared branch, we construct a modality-shared semantic center for each class $c$. 
Let $\mathcal{S}_c$ denote the samples associated with class $c$. 
The center at the $l$-th adapted Transformer block is defined as
\begin{equation}
\mu_{c,l}^{\mathrm{sh}}
=
\frac{
\sum_{i\in\mathcal{S}_c}
\gamma_i p_{i,l}
}{
\left\|
\sum_{i\in\mathcal{S}_c}
\gamma_i p_{i,l}
\right\|_2+\epsilon
},
\end{equation}
where $\gamma_i$ is selected from $\{\gamma_i^{o},\gamma_i^{v},\gamma_i^{t}\}$ according to the missing modality of sample $i$.

The shared compactness loss is then formulated as
\begin{equation}
\mathcal{L}_{sc}
=
\frac{1}{LC}
\sum_{l=1}^{L}
\sum_{c=1}^{C}
\frac{
\sum_{i\in\mathcal{S}_c}
\gamma_i
\left\|
p_{i,l}
-
\mu_{c,l}^{\mathrm{sh}}
\right\|_2^2
}{
\sum_{i\in\mathcal{S}_c}
\gamma_i
}.
\end{equation}

To prevent the modality-specific branch from duplicating the compact semantics learned by the modality-shared branch, we introduce a shared-specific separation loss:
\begin{equation}
\mathcal{L}_{sep}
=
\frac{1}{L|\mathcal{D}|}
\sum_{l=1}^{L}
\sum_{i\in\mathcal{D}}
\left\langle
p_{i,l},
q_{i,l}
\right\rangle^{2}.
\end{equation}
This separation objective reduces directional overlap between the modality-shared and modality-specific branches.

\begin{table*}[!t]
\centering
\small
\setlength{\tabcolsep}{5.5pt}
\renewcommand{\arraystretch}{0.1}
\setlength{\aboverulesep}{0.18ex}
\setlength{\belowrulesep}{0.18ex}
\setlength{\cmidrulesep}{0.10ex}
\resizebox{\textwidth}{!}{%
\begin{tabular}{l |c |cc| *{8}{c}}
\toprule
Dataset & $\eta$ & Image & Text
& CoOp & MMP & MaPLe & DePT & DCP & SyP & MoRA & Ours \\
\midrule

\multirow{9}{*}{\shortstack{\\ \\ \\ \\ \\ \\ \\ \\ \\MM-IMDb\\(F1-Macro)}}
& \multirow{3}{*}{\shortstack{\\ 50$\%$}}
& 100$\%$ & 50$\%$
& 48.06 & 48.88 & 49.58 & 50.64 & 52.13 & 53.90
& \underline{54.62} & \textbf{56.03} \\
&
& 50$\%$ & 100$\%$
& 49.89 & 51.46 & 52.32 & 52.78 & 54.32 & 56.27
& \underline{57.61} & \textbf{58.62} \\
&
& 75$\%$ & 75$\%$
& 48.37 & 49.32 & 49.56 & 50.87 & 52.32 & 55.02
& \underline{55.88} & \textbf{57.43} \\
\cmidrule(lr){2-12}

&
\multirow{3}{*}{\shortstack{\\70$\%$}}
& 100$\%$ & 30$\%$
& 44.13 & 45.64 & 45.52 & 46.38 & 48.52 & 51.37
& \underline{52.56} & \textbf{53.56} \\
&
& 30$\%$ & 100$\%$
& 48.82 & 50.52 & 50.64 & 52.13 & 53.14 & 54.20
& \underline{56.39} & \textbf{57.65} \\
&
& 65$\%$ & 65$\%$
& 46.84 & 48.12 & 49.16 & 50.32 & 51.42 & 52.90
& \underline{52.97} & \textbf{55.38} \\
\cmidrule(lr){2-12}

&
\multirow{3}{*}{\shortstack{\\90$\%$}}
& 100$\%$ & 10$\%$
& 44.76 & 45.32 & 46.84 & 47.56 & 49.26 & 50.21
& \underline{50.67} & \textbf{52.70} \\
&
& 10$\%$ & 100$\%$
& 48.32 & 49.12 & 50.13 & 50.88 & 52.22 & \underline{53.72}
& 53.57 & \textbf{55.51} \\
&
& 55$\%$ & 55$\%$
& 44.12 & 44.87 & 45.12 & 46.54 & 48.04 & 49.63
& \underline{51.64} & \textbf{53.56} \\

\midrule

\multirow{9}{*}{\shortstack{\\ \\ \\ \\ \\ \\ \\ \\ \\Food-101\\(Accuracy)}}
& \multirow{3}{*}{\shortstack{\\50$\%$}}
& 100$\%$ & 50$\%$
& 77.45 & 77.89 & 79.64 & 80.16 & 82.11 & 83.20
& \underline{84.41} & \textbf{84.79} \\
&
& 50$\%$ & 100$\%$
& 87.02 & 87.16 & 87.35 & 82.14 & 89.12 & \underline{89.64}
& 89.63 & \textbf{89.78} \\
&
& 75$\%$ & 75$\%$
& 81.24 & 81.72 & 82.34 & 83.12 & 85.24 & 86.17
& \underline{86.68} & \textbf{86.94} \\
\cmidrule(lr){2-12}

&
\multirow{3}{*}{\shortstack{\\70$\%$}}
& 100$\%$ & 30$\%$
& 76.34 & 76.52 & 77.02 & 77.34 & 78.87 & 79.56
& \underline{80.85} & \textbf{81.77} \\
&
& 30$\%$ & 100$\%$
& 84.78 & 85.64 & 85.89 & 86.12 & 87.32 & \underline{88.67}
& 88.01 & \textbf{88.73} \\
&
& 65$\%$ & 65$\%$
& 78.87 & 79.12 & 79.84 & 81.46 & 81.87 & 82.45
& \underline{83.77} & \textbf{84.48} \\
\cmidrule(lr){2-12}

&
\multirow{3}{*}{\shortstack{\\90$\%$}}
& 100$\%$ & 10$\%$
& 71.87 & 73.14 & 73.46 & 74.12 & 75.26 & 76.33
& \underline{78.41} & \textbf{78.57} \\
&
& 10$\%$ & 100$\%$
& 81.67 & 82.14 & 83.12 & 83.56 & 85.78 & 86.41
& \underline{86.77} & \textbf{86.83} \\
&
& 55$\%$ & 55$\%$
& 76.46 & 76.58 & 77.85 & 78.12 & 79.87 & 81.03
& \underline{81.09} & \textbf{81.83} \\

\midrule

\multirow{9}{*}{\shortstack{\\ \\ \\ \\ \\ \\ \\ \\ \\Hateful Memes\\(AUROC)}}
& \multirow{3}{*}{\shortstack{\\50$\%$}}
& 100$\%$ & 50$\%$
& 60.56 & 60.31 & 60.87 & 61.87 & 62.32 & 68.25
& \underline{70.66} & \textbf{72.28} \\
&
& 50$\%$ & 100$\%$
& 62.41 & 62.35 & 63.13 & 63.88 & 64.46 & 66.80
& \underline{71.58} & \textbf{71.95} \\
&
& 75$\%$ & 75$\%$
& 64.87 & 65.84 & 65.46 & 65.86 & 66.02 & 68.16
& \underline{69.58} & \textbf{69.88} \\
\cmidrule(lr){2-12}

&
\multirow{3}{*}{\shortstack{\\70$\%$}}
& 100$\%$ & 30$\%$
& 60.74 & 61.12 & 61.26 & 61.56 & 62.82 & 68.94
& \underline{69.43} & \textbf{70.88} \\
&
& 30$\%$ & 100$\%$
& 62.74 & 63.24 & 63.14 & 63.48 & 64.12 & 66.98
& \underline{70.68} & \textbf{70.99} \\
&
& 65$\%$ & 65$\%$
& 64.82 & 65.04 & 65.23 & 65.48 & 66.08 & 68.42
& \underline{70.15} & \textbf{72.13} \\
\cmidrule(lr){2-12}

&
\multirow{3}{*}{\shortstack{\\90$\%$}}
& 100$\%$ & 10$\%$
& 60.03 & 57.21 & 60.74 & 61.14 & 62.08 & \underline{69.70}
& 68.52 & \textbf{69.84} \\
&
& 10$\%$ & 100$\%$
& 61.46 & 61.52 & 61.87 & 62.42 & 63.87 & 64.54
& \underline{68.78} & \textbf{69.76} \\
&
& 55$\%$ & 55$\%$
& 64.32 & 63.34 & 64.85 & 65.37 & 66.78 & \underline{68.93}
& 68.37 & \textbf{69.12} \\

\bottomrule
\end{tabular}%
}
\caption{Performance comparison on MM-IMDb, Food-101, and Hateful Memes under different missing ratios. Image and Text denote the corresponding modality-retention ratios.}
\label{tab:main_results}
\end{table*}

The final SSBD objective is
\begin{equation}
\mathcal{L}_{SSBD}
=
\mathcal{L}_{sc}
+
\lambda_{sep}
\mathcal{L}_{sep}.
\end{equation}

By combining shared compactness with branch separation, SSBD organizes the limited low-rank adaptation space into more distinct semantic roles, encouraging the shared branch to capture recoverable semantics while reducing its directional overlap with the modality-specific branch.

\subsection{Training Objective and Prediction}
\label{sec:objective}

The overall training objective is
\begin{equation}
\mathcal{L}
=
\mathcal{L}_{\mathrm{cls}}
+
\lambda_{\mathrm{CMC}}\mathcal{L}_{\mathrm{CMC}}
+
\lambda_{\mathrm{SSBD}}\mathcal{L}_{\mathrm{SSBD}}.
\end{equation}

The Global prediction retains the original prediction for complete-modality samples and combines the main and auxiliary predictions for missing-modality samples using fixed fusion weights:
\begin{equation}
\hat{y}_i^{\mathrm{Global}}
=
\begin{cases}
\hat{y}_i^{o}, & i\in\mathcal{D}^{o},\\
(1-\rho_v)\hat{y}_i+\rho_v\hat{y}_i^{v}, & i\in\mathcal{D}^{v},\\
(1-\rho_t)\hat{y}_i+\rho_t\hat{y}_i^{t}, & i\in\mathcal{D}^{t}.
\end{cases}
\end{equation}
Here, $\rho_v$ and $\rho_t$ control the contributions of the corresponding auxiliary predictions.
The weighted fusion incorporates the recovered missing-modality semantics from the auxiliary prediction into the Global prediction, while preserving the discriminative information carried by the main prediction.

\begin{figure*}[t]
    \centering
    \includegraphics[width=\textwidth]{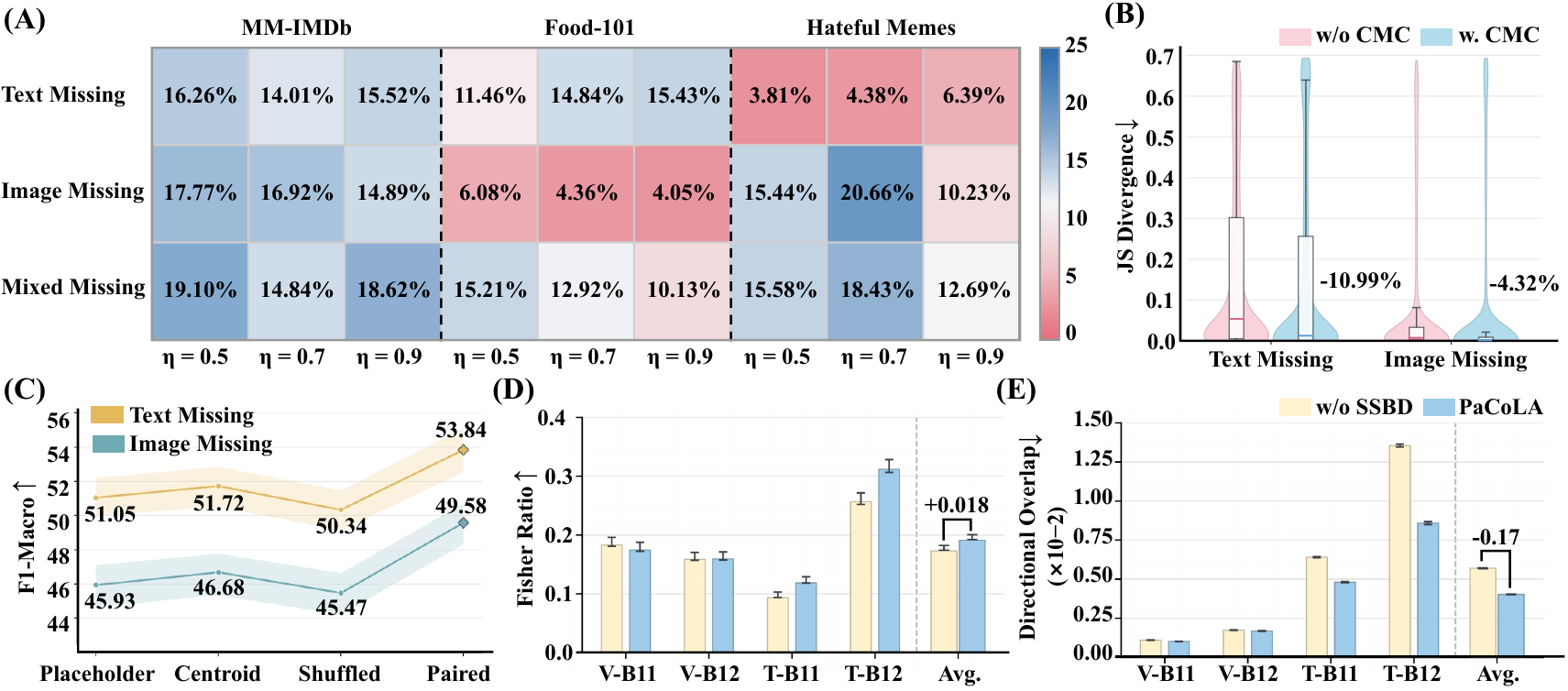}
    \caption{Analysis of the proposed method. (A) Proportion of erroneous main predictions corrected by modality completion. (B) CMC ablation on prediction divergence from complete-sample predictions. (C) Comparison of different modality completion strategies. (D--E) SSBD ablation on the Fisher ratio of modality-shared responses and shared–specific directional overlap in the last two vision and text Transformer blocks.}
    \label{fig:exps}
\end{figure*}

\section{Experiments}
\subsection{Experimental Details}
\noindent\textbf{Datasets and Metrics.}
We conduct experiments on three image-text benchmarks. MM-IMDb~\cite{arevalo2017gated} combines movie posters and plot descriptions for multi-label genre classification, evaluated using F1-Macro. Food-101~\cite{wang2015recipe} pairs food images with recipe texts for food recognition using Accuracy. Hateful Memes~\cite{kiela2020hateful} requires joint image-text reasoning for detection, with performance measured by AUROC. For clarity, the Methodology presents $\mathcal{L}_{\mathrm{cls}}$ and $\mathcal{L}_{\mathrm{CMC}}$ as instantiated for Food-101, while their dataset-specific formulations and other implementation choices are detailed in Appendix~\ref{app:dataset_specific}.

\noindent\textbf{Experimental Settings.}
Following prior works~\cite{lee2023multimodal,hu2024deep,zhang2025synergistic}, we evaluate text-, image-, and mixed-missing settings with $\eta\in\{50\%,70\%,90\%\}$. Their image-text retention ratios are $(1,1-\eta)$, $(1-\eta,1)$, and $(1-\eta/2,1-\eta/2)$, respectively. In the mixed setting, each sample retains at least one modality. Implementation details, including the hardware setup, prototype-bank construction, and hyperparameter selection, are provided in Appendix~\ref{app:implementation_details}.

\noindent\textbf{Compared Methods.}
We compare PaCoLA with representative parameter-efficient fine-tuning methods for vision-language models, including CoOp~\cite{zhou2022learning}, MMP~\cite{lee2023multimodal}, MaPLe~\cite{khattak2023maple}, DePT~\cite{zhang2024dept},  DCP~\cite{hu2024deep}, SyP~\cite{zhang2025synergistic}, and MoRA~\cite{zhao2026mora}.

\subsection{Main Results}

Table~\ref{tab:main_results} compares PaCoLA with existing methods on three datasets under different missing ratio settings. PaCoLA ranks first in all 27 settings, with average gains of 1.60 in F1-Macro on MM-IMDb, 0.38 in Accuracy on Food-101, and 0.82 in AUROC on Hateful Memes over the strongest competitor. The larger improvement on MM-IMDb highlights the advantage of sample-adaptive completion for multi-label recognition. Unlike global mapping, PaCoLA performs sample-adaptive completion to recover the label evidence relevant to each instance. Notably, in the mixed missing setting at $\eta=70\%$, PaCoLA improves the results from 52.97 to 55.38 on MM-IMDb and from 70.15 to 72.13 on Hateful Memes. This consistency indicates that PaCoLA can recover complementary evidence from either available modality rather than relying on a fixed dominant modality.

To evaluate the effect of recovered semantics on the main predictions, Fig.~\ref{fig:exps} (A) reports the proportion of incorrect main predictions successfully corrected after modality completion. MM-IMDb maintains high correction ratios across all missing conditions (14.01\%--19.10\%), showing balanced benefits from recovering either modality. Food-101 and Hateful Memes exhibit opposite modality imbalances. Food-101 benefits more from text completion (11.46\%--15.43\% versus 4.05\%--6.08\%), indicating that recovered textual semantics provide more influential category cues for recognition. In contrast, Hateful Memes benefits more from visual completion (10.23\%--20.66\% versus 3.81\%--6.39\%), reflecting the importance of visual context for interpreting cross-modal semantic conflicts. These corrections suggest that the recovered features provide complementary recognition cues.

\subsection{Analysis of Modality Completion and Calibration}
Under the mixed setting at $\eta=70\%$, Table~\ref{tab:component_ablation} evaluates the progressive contribution of each component. C2MPB alone brings only limited gains across the three datasets, suggesting that modality completion alone is insufficient to yield substantial recognition gains. With CMC, the results increase from 53.40 to 54.03, 83.81 to 84.14, and 70.17 to 71.32, showing that prediction calibration enables the recovered semantics to contribute more effectively to recognition. Adding SSBD further improves the results to 55.38, 84.48, and 72.13 by enhancing category-consistent shared responses and reducing their directional overlap with modality-specific responses. Overall, the complete model surpasses the corresponding baselines by 2.41, 0.71, and 1.98, confirming the complementary effects of the three components.

\begin{table}[t]
\centering
\setlength{\tabcolsep}{1.5pt}
\renewcommand{\arraystretch}{1.00}
\resizebox{\columnwidth}{!}{%
\begin{tabular}{ccc|ccc}
\toprule
C2MPB & CMC & SSBD
& MM-IMDb
& Food-101
& Hateful Memes \\
\midrule
& &
& 52.97 & 83.77 & 70.15 \\

\checkmark & &
& 53.40 & 83.81 & 70.17 \\

\checkmark & \checkmark &
& 54.03 & 84.14 & 71.32 \\

\checkmark & \checkmark & \checkmark
& \textbf{55.38}
& \textbf{84.48}
& \textbf{72.13} \\
\bottomrule
\end{tabular}%
}
\caption{Ablation study of the proposed components.}
\label{tab:component_ablation}
\end{table}

To further analyze modality completion under the mixed setting with $\eta=70\%$, Fig.~\ref{fig:exps} (C) compares different completion strategies on MM-IMDb. We select MM-IMDb because its multi-label samples exhibit rich intra-class cross-modal variations. Paired prototypes achieve 53.84 and 49.58 F1-Macro under text and image missing, exceeding class centroids by 2.12 and 2.90 points, respectively. This highlights the value of local paired correspondences, as centroids obscure intra-class variations while shuffling breaks visual-textual alignment. Table~\ref{tab:k_sensitivity} examines the sensitivity to the number of prototype pairs per class. The best results are obtained at $K=8$, $4$, and $64$ on MM-IMDb, Food-101, and Hateful Memes, respectively. Hateful Memes may benefit from a larger $K$ due to its diverse visual-textual interactions, whereas excessive subdivision at $K=256$ reduces AUROC from 72.13 to 66.92. 

Fig.~\ref{fig:exps} (B) evaluates CMC on Food-101 by measuring the JS divergence between counterfactual predictions and their original predictions. The JS divergence quantifies their prediction discrepancy, with a lower value indicating better preservation of recognition behavior. CMC reduces the JS divergence by 10.99\% and 4.32\% under text and image missing, respectively. This confirms that CMC brings completed predictions closer to original recognition behavior.

\begin{table}[t]
\small
\centering
\setlength{\tabcolsep}{6.1pt}
\renewcommand{\arraystretch}{0.75}
\resizebox{\columnwidth}{!}{%
\begin{tabular}{lccccc}
\toprule

\rowcolor{gray!10}
\multicolumn{6}{c}{\textbf{MM-IMDb (mixed missing $\eta$=70$\%$)}} \\
$K$
& 2 & 4 & 8 & 16 & 32 \\
F1-Macro
& 54.53 & 53.38 & \textbf{55.38} & 54.20 & 53.90 \\

\rowcolor{gray!10}
\multicolumn{6}{c}{\textbf{Food-101 (mixed missing $\eta$=70$\%$)}} \\
$K$
& 1 & 2 & 4 & 8 & 16 \\
Accuracy
& 84.01 & 84.15 & \textbf{84.48}
& 84.03 & 84.24 \\

\rowcolor{gray!10}
\multicolumn{6}{c}{\textbf{Hateful Memes (mixed missing $\eta$=70$\%$)}} \\
$K$
& 16 & 32 & 64 & 128 & 256 \\
AUROC
& 70.24 & 69.72 & \textbf{72.13}
& 70.19 & 66.92 \\

\bottomrule
\end{tabular}%
}
\caption{Sensitivity analysis of the hyperparameter $K$.}
\label{tab:k_sensitivity}
\end{table}

\begin{table}[t]
\centering
\setlength{\tabcolsep}{2.8pt}
\renewcommand{\arraystretch}{1.0}
\resizebox{\columnwidth}{!}{%
\begin{tabular}{lccccc}
\toprule
Dataset
& Missing Type
& Q1
& Q2
& Q3
& Q4 \\
\midrule

\multirow{2}{*}{MM-IMDb}
& Text
& 0.651 & 0.655 & 0.656 & \textbf{0.666} \\
& Image
& 0.504 & 0.508 & 0.511 & \textbf{0.543} \\

\rowcolor{gray!10}
& Text
& 0.316 & 0.323 & 0.338 & \textbf{0.391} \\
\rowcolor{gray!10}
\multirow{-2}{*}{Food-101}
& Image
& 0.488 & 0.492 & 0.511 & \textbf{0.532} \\

\multirow{2}{*}{Hateful Memes}
& Text
& 0.934 & \textbf{0.937} & 0.928 & 0.931 \\
& Image
& 0.485 & 0.489 & 0.487 & \textbf{0.492} \\
\bottomrule
\end{tabular}%
}
\caption{Cosine similarity between recovered and original response across retrieval-similarity quartiles.}
\label{tab:reliability}
\end{table}

\subsection{Analysis of Shared-Specific Branch Decoupling}

To validate whether C2MPB retrieval similarity reflects recovery quality, Table~\ref{tab:reliability} divides samples into four quartiles according to their retrieval similarities under the mixed setting at $\eta=70\%$, with Q1 and Q4 representing the lowest and highest 25\%, respectively. Recovery quality is measured by the cosine similarity between the recovered response and the original response of the missing modality, which is used only for this post-inference evaluation. A positive association between retrieval similarity and recovery quality is observed on MM-IMDb and is particularly pronounced on Food-101, where recovery quality increases from 0.316 to 0.391 for text and from 0.488 to 0.532 for images. The weaker trend on Hateful Memes may reflect greater diversity and context dependence. Overall, retrieval similarity provides a meaningful reliability signal for SSBD to organize shared responses into more compact category structures.

To evaluate SSBD, Figs.~\ref{fig:exps} (D) and (E) analyze the shared and specific responses from the last two Transformer blocks on Food-101 under the mixed setting at $\eta=70\%$. The Fisher ratio evaluates the category structure of shared responses, while directional overlap measures redundancy between the two branches. SSBD increases the average Fisher ratio by 0.018 and reduces the overlap by \(0.17\times10^{-2}\). These results show that SSBD encourages the modality-shared branch to learn more category-compact responses while reducing its redundancy with the modality-specific branch.

\begin{figure}[!t]
	\centering
	\includegraphics[width=\linewidth]{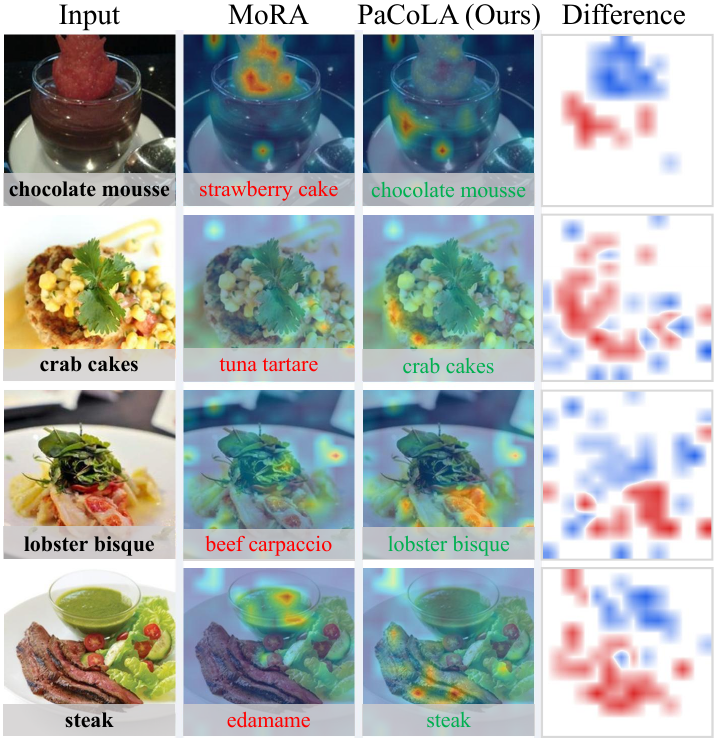}
    \caption{Qualitative comparison between MoRA and PaCoLA on challenging examples. Red and blue indicate higher spatial activation from MoRA and PaCoLA, respectively.}
    \label{fig:qualitative}
\end{figure}

For qualitative comparison, Fig.~\ref{fig:qualitative} visualizes the spatial activation differences between MoRA and PaCoLA on challenging Food-101 samples. Red and blue indicate regions more strongly activated by MoRA and PaCoLA, respectively. PaCoLA shows stronger activations on target objects, whereas MoRA is more activated in surrounding regions. Additional experiments are provided in Appendix~\ref{sec:supp_additional_experiments}.

\section{Conclusion}

In this work, we studied missing-modality classification by exploiting paired visual-textual prototypes from complete-modality samples. Existing methods overlook these correspondences and inadequately organize shared and modality-specific branches. To address these issues, we proposed PaCoLA, a paired correspondence-guided low-rank adaptation framework. C2MPB retrieves paired prototypes relevant to each sample to recover missing responses, CMC calibrates completed predictions using original predictions and ground-truth labels, and SSBD uses retrieval similarity to promote category-compact shared responses while reducing branch redundancy. Extensive experiments demonstrate the effectiveness of PaCoLA and each component. 

\section*{Acknowledgments}

This work was supported in part by the New Generation Artificial Intelligence-National Science and Technology Major Project under Grant No.2025ZD0123601, the National Natural Science Foundation of China (Nos. 62276203, 62571294), the Open Research Fund from Guangdong Laboratory of Artificial Intelligence and Digital Economy (SZ) (No. GML-KF-26-09), and the Fundamental Research Funds for the Central Universities (YJSJ26016).

\bibliography{arxiv_references}


\twocolumn[
\begin{center}
{\Large\bfseries
Supplementary Material for PaCoLA: Guiding Low-Rank Adaptation with
Paired-Prototype Completion for Visual Recognition with Missing Modalities
\par}
\end{center}
\vspace{5em}
]

\setcounter{secnumdepth}{2}
\setcounter{figure}{0}
\setcounter{table}{0}
\setcounter{equation}{0}
\setcounter{algorithm}{0}
\renewcommand{\thefigure}{S\arabic{figure}}
\renewcommand{\thetable}{S\arabic{table}}
\renewcommand{\theequation}{S\arabic{equation}}

\appendix
\section*{Supplementary Overview}

This supplementary material is organized into four sections.
Section A provides dataset-specific formulations and the construction
and update protocol of C2MPB. Section B presents implementation details
and additional descriptions of the compared methods. Section C reports
extended experiments, efficiency analyses, and qualitative results.
Section D provides the generative AI use statement.

\section{Dataset-Specific Formulations}
\label{app:dataset_specific}

The main paper instantiates the classification and counterfactual
calibration objectives using Food-101 for clarity. This section specifies
their forms for all three datasets and reports the formal construction and
update protocol of the Complete-to-Missing Prototype Bank (C2MPB). Unless
otherwise stated, all notation follows the main paper.

\subsection{Task and Missingness Protocols}
\label{app:task_protocols}

Table~\ref{tab:dataset_protocols} summarizes the task definitions and the effective sample counts processed by the dataloader. Food-101 and
Hateful Memes are treated as single-label classification tasks. Hateful
Memes uses two Softmax outputs, and its AUROC is computed from the continuous
positive-class score $\hat{y}_{i,1}$. MM-IMDb is a 23-label classification
task and is evaluated using F1-Macro with a per-label threshold of $0.5$.
Each MM-IMDb movie may contain multiple plots; every plot is treated as one
effective instance and inherits the movie-level label vector and missingness
mask.

The formal experiments use $\eta\in\{50\%,70\%,90\%\}$ as the
\emph{missing ratio}. The three settings induce the subsets in
Table~\ref{tab:missing_protocols}, where $\mathcal D^v$ contains
text-missing samples and $\mathcal D^t$ contains image-missing samples.
In the mixed-missing setting, $\mathcal D^v$ and $\mathcal D^t$ are
mutually exclusive, so every sample retains at least one modality.
Separate masks are persisted for the training, validation, and test splits
and are shared across all compared methods. For MM-IMDb, a mask is sampled
once per movie and broadcast to all its plots.

\subsection{Dataset-Specific Objectives}
\label{app:dataset_objectives}

\paragraph{Food-101 and Hateful Memes.}
For both datasets, the activated prediction
$\hat{\mathbf y}_i$ in Eq.~(1) is obtained using Softmax. Their
classification objective is therefore exactly the categorical
cross-entropy in Eq.~(2). Likewise, the CMC objective follows Eq.~(9):
the detached complete-modality prediction $\hat{\mathbf y}_i^o$ is the
target of the two categorical KL terms, whereas
$\mathbf y_i^o$ supervises the two counterfactual predictions through
categorical cross-entropy. Thus, Hateful Memes differs from Food-101 in
the number of classes and the evaluation metric, but not in the form of
$\mathcal L_{\mathrm{cls}}$ or $\mathcal L_{\mathrm{CMC}}$.

\begin{table}[!tb]
\centering
\setlength{\tabcolsep}{12pt}
\renewcommand{\arraystretch}{1.2}
\resizebox{\columnwidth}{!}{%
\begin{tabular}{@{}lcl@{}}
\toprule
Dataset & Task & Train / Val / Test \\
\midrule
MM-IMDb
& 23-label
& 32,278 / 5,411 / 16,120 \\

Food-101
& 101-class
& 61,221 / 6,751 / 22,716\\

Hateful Memes
& 2-class
& 8,500 / 500 / 1,000\\

\bottomrule
\end{tabular}%
}
\caption{Task definitions and dataset split statistics of the three benchmark datasets.}
\label{tab:dataset_protocols}
\end{table}

\begin{table}[!tb]
\centering
\setlength{\tabcolsep}{5pt}
\renewcommand{\arraystretch}{1}
\resizebox{\columnwidth}{!}{%
\begin{tabular}{@{}l@{\hspace{40pt}}c@{\hspace{40pt}}c@{\hspace{40pt}}c}
\toprule
Setting
& $\mathcal D^o$
& $\mathcal D^v$
& $\mathcal D^t$ \\
\midrule
Text missing
& $1-\eta$
& $\eta$
& $0$ \\

Image missing
& $1-\eta$
& $0$
& $\eta$ \\

Mixed missing
& $1-\eta$
& $\eta/2$
& $\eta/2$ \\
\bottomrule
\end{tabular}%
}
\caption{Composition of each modality-missing setting. }
\vspace{-1pt}
\label{tab:missing_protocols}
\end{table}

\paragraph{MM-IMDb.}
The entries of $\hat{\mathbf y}_i$ are independently activated by Sigmoid
because the genres are not mutually exclusive. Accordingly, Eq.~(2) is
instantiated using the standard binary cross-entropy (BCE)
loss~\cite{goodfellow2016deep}:
\begin{equation}
\mathcal L_{\mathrm{cls}}
=
\frac{1}{N}
\sum_{i=1}^{N}
\mathrm{BCE}\!\left(
\mathbf y_i,\hat{\mathbf y}_i
\right).
\label{eq:app_mmimdb_cls}
\end{equation}
Here, $\mathbf y_i$ is the multi-hot genre label and
$\hat{\mathbf y}_i$ contains the corresponding label probabilities.
The loss independently supervises the presence or absence of each genre,
allowing multiple genres to be assigned to the same sample.

\begin{algorithm}[t]
\caption{C2MPB Construction and Update}
\label{alg:c2mpb_update}
\small
\begin{algorithmic}[1]
\Require Complete-modality subset
$\mathcal D^o=
\{(v_i^o,t_i^o,y_i^o)\}_{i=1}^{N_o}$,
EMA encoders $\Psi_{\mathrm{EMA}}$;
class number $C$; cluster number $K$
\Ensure Complete-to-Missing Prototype Bank $\mathcal M$

\Function{BuildBank}{$\mathcal D^o,\Psi_{\mathrm{EMA}},C,K$}
    \State $\mathcal M\gets\varnothing$
    \State $(f_i^{\mathrm{vis},o},f_i^{\mathrm{text},o})
        \gets
        \Psi_{\mathrm{EMA}}(v_i^o,t_i^o)$
    \For{$c=1$ to $C$}
        \State $\{\mathcal G_{c,k}\}_{k=1}^{K}
        \gets\operatorname{KMeans}_{K}
        \{[f_i^{\mathrm{vis},o},f_i^{\mathrm{text},o}]
        \mid y_{i,c}^{o}=1\}$
        \For{$k=1$ to $K$}
            \If{$|\mathcal G_{c,k}|\geq2$}
                \State $\displaystyle
                (m_{c,k}^{\mathrm{vis}},m_{c,k}^{\mathrm{text}})
                \gets
                \frac{1}{|\mathcal G_{c,k}|}
                \sum_{i\in\mathcal G_{c,k}}
                (f_i^{\mathrm{vis},o},f_i^{\mathrm{text},o})$
                \State $\mathcal M\gets\mathcal M\cup
                \{(m_{c,k}^{\mathrm{vis}},
                m_{c,k}^{\mathrm{text}})\}$
            \EndIf
        \EndFor
    \EndFor
    \State \Return $\operatorname{Detach}(\mathcal M)$
\EndFunction

\Statex
\For{each training epoch $e$}
    \State $\mathcal M_e\gets
    \Call{BuildBank}
    {\mathcal D^o,\Psi_{\mathrm{EMA}},C,K}$
    \State Keep $\mathcal M_e$ fixed throughout epoch $e$
\EndFor
\State
\Comment{Rebuild using the selected checkpoint}
\end{algorithmic}
\end{algorithm}

The MM-IMDb form of Eq.~(9) is then
{\small
\begin{align}
\mathcal L_{\mathrm{CMC}}
&=
\frac{1}{|\mathcal D^o|}
\sum_{i\in\mathcal D^o}
\Big\{
\mathrm{KL}_{\mathrm{B}}\!\left(
\hat{\mathbf y}_i^o
\big\|
\hat{\mathbf y}_i^{o|\mathrm{vis}}
\right)
+
\mathrm{KL}_{\mathrm{B}}\!\left(
\hat{\mathbf y}_i^o
\big\|
\hat{\mathbf y}_i^{o|\mathrm{text}}
\right)
\notag\\[-1mm]
&+
\lambda_y\!\left[
\mathrm{BCE}\!\left(
\mathbf y_i^o,\hat{\mathbf y}_i^{o|\mathrm{vis}}
\right)
+
\mathrm{BCE}\!\left(
\mathbf y_i^o,\hat{\mathbf y}_i^{o|\mathrm{text}}
\right)
\right]
\Big\}.
\label{eq:app_mmimdb_cmc}
\end{align}
}

where $\mathrm{KL}_{\mathrm B}$ denotes the label-averaged Bernoulli KL
divergence, treating each label as an independent Bernoulli variable.
The two $\mathrm{KL}_{\mathrm B}$ terms preserve the complete-sample
prediction under counterfactual modality masking, while the two BCE terms
provide ground-truth label supervision. In implementation,
$\mathrm{KL}_{\mathrm B}$ is computed using an equivalent soft-target
binary cross-entropy with logits.

For all datasets, CMC is constructed only from complete training samples
in $\mathcal D^o$. Each such sample yields the two counterfactual
predictions in Eq.~(8), obtained by masking and completing the text or
image feature, respectively. Here, ``counterfactual'' denotes an
operationally constructed missing-modality view rather than a causally
identifiable counterfactual outcome.

\subsection{C2MPB Construction and Update}
\label{app:bank_construction}

For Food-101 and Hateful Memes, each complete training sample is assigned
only to its single ground-truth class. Following label-specific prototype
construction in multilabel learning~\cite{zhang2015lift,hang2022end}, a
complete MM-IMDb sample participates in the prototype construction of class
$c$ whenever $y_{i,c}^{o}=1$. The same sample may therefore participate once,
at full weight, in the class-wise clustering of multiple positive genres,
whereas negative labels do not create class membership.

Algorithm~\ref{alg:c2mpb_update} summarizes the construction and update of
C2MPB. Within each class, K-means is performed on the concatenated visual and
textual features of its associated complete training samples. The shared
cluster assignment $\mathcal G_{c,k}$ is then used to average the visual and
textual features separately within the same cluster, producing the paired
prototype $(m_{c,k}^{\mathrm{vis}},m_{c,k}^{\mathrm{text}})$. Consequently,
the two prototype banks preserve visual--textual correspondence through their
shared cluster membership.

Only complete samples from the training split are used to construct the bank.
Clusters containing fewer than two samples are treated as invalid and excluded
from subsequent retrieval. During training, the epoch-wise bank provides paired
prototypes for counterfactual modality completion and prototype-conditioned
optimization. Since the representation space evolves during training, the bank
is rebuilt at the beginning of each epoch using complete-modality features
extracted by the EMA model, whose parameters are updated with a decay rate of
$0.999$. Once constructed, the paired prototypes and cluster assignments are
detached and kept fixed throughout the corresponding epoch; they are not
directly optimized through back-propagation. Although the EMA model continues
to be updated during that epoch, its updated parameters affect the bank only
when the bank is rebuilt at the beginning of the next epoch. After checkpoint
selection, the bank is rebuilt once using the EMA model associated with the
selected checkpoint, ensuring that the evaluation prototypes are consistent
with the final representation space. Validation and test samples are never
involved in bank construction or updating.

\begin{table}[t]
\centering
\setlength{\tabcolsep}{5pt}
\renewcommand{\arraystretch}{1}
\resizebox{\columnwidth}{!}{%
\begin{tabular}{@{}l@{\hspace{40pt}}c@{\hspace{40pt}}c}
\toprule
Dataset / Configuration & $K$ & $S$ \\
\midrule
Food-101, all configurations
& 4 & 3 \\

MM-IMDb, all configurations
& 8 & 3 \\

Hateful Memes, all configurations
& 64 & 5 \\
\bottomrule
\end{tabular}%
}
\caption{Formal C2MPB configurations.}
\label{tab:bank_configurations}
\end{table}

\begin{table}[!tb]
\centering
\setlength{\tabcolsep}{5pt}
\renewcommand{\arraystretch}{1.0}
\resizebox{\columnwidth}{!}{%
\begin{tabular}{@{}lccc}
\toprule
Dataset
& Class-restricted
& Class-agnostic
& $\Delta$ \\
\midrule
MM-IMDb
& 55.38
& \textbf{55.50}
& +0.12 \\

Food-101
& 84.48
& \textbf{84.54}
& +0.06 \\

Hateful Memes
& \textbf{72.13}
& 70.16
& -1.97 \\
\bottomrule
\end{tabular}%
}
\caption{Comparison of class-restricted and class-agnostic training retrieval under mixed missingness with $\eta=70\%$.}
\label{tab:retrieval_ablation}
\end{table}

Table~\ref{tab:bank_configurations} reports the class-wise cluster budget $K$
and the number of retrieved prototype pairs $S$ used for each dataset and
setting. Here, $K$ specifies the maximum number of clusters per class,
bounded by the available complete training samples, with invalid clusters
excluded.  Accordingly, $K$ is selected using mean validation
performance over seeds $\{42,43,44\}$ under mixed missingness
($\eta=70\%$), which covers both completion directions with 30\%
complete samples. The selected $K$ is fixed across all nine settings,
with a maximum AUROC gap of 0.37 points on Hateful Memes relative
to setting-specific validation selection. During training, retrieval is restricted to prototype pairs
associated with the ground-truth class (all positive labels for MM-IMDb),
including CMC views. To assess this choice, we compare it with class-agnostic
training retrieval under mixed missingness with $\eta=70\%$
(Table~\ref{tab:retrieval_ablation}). The latter changes performance by
+0.12, +0.06, and -1.97 points on MM-IMDb, Food-101, and Hateful Memes,
respectively, supporting class-restricted retrieval during training.
During validation and test, retrieval instead compares the available
modality with all valid prototype pairs and aggregates the class-agnostic
Top-$S$ pairs using Eqs.~(5)--(6), without using labels.

\section{Implementation Details}
\label{app:implementation_details}

\noindent\textbf{Environment.}
Our implementation is based on Python 3.12.13 and PyTorch 2.6.0 with CUDA 12.4. All experiments are conducted on a server equipped with eight NVIDIA GeForce RTX 4090 GPUs, with each experimental setting trained on a single GPU. The efficiency results reported in this work are measured on a single NVIDIA GeForce RTX 4090 GPU. We employ the pretrained CLIP ViT-B/16 as the vision--language backbone for all three datasets.

\noindent\textbf{Model Configuration.}
The original parameters of the visual and textual encoders are frozen, and PaCoLA is inserted only into the last two Transformer blocks of both encoders. For MM-IMDb, we adapt the query and key projections with a rank of 4 for the shared, vision-specific, and text-specific branches. For Food-101, the query and value projections are adapted with the same rank configuration. For Hateful Memes, PaCoLA is applied to the key and value projections with a rank of 8 for all three branches. During training, only the inserted low-rank modules and the classifier are optimized. C2MPB, CMC, and SSBD introduce no additional trainable parameters. Therefore, PaCoLA maintains the same number of trainable parameters as the MoRA baseline.

\noindent\textbf{Training Configuration.}
All models are optimized using AdamW with $\beta_1=0.9$, $\beta_2=0.98$, and $\epsilon=10^{-8}$. We adopt cosine learning-rate decay with a linear warm-up over the first 10\% of the training steps. For MM-IMDb and Food-101, the models are trained for 20 epochs with a batch size of 256, an initial learning rate of $0.01$, and a weight decay of $0.02$. For Hateful Memes, training is performed for 5 epochs with a batch size of 16, an initial learning rate of $0.01$, and a weight decay of $0.1$. 

\noindent\textbf{Additional Details on the Compared Methods.}
We provide additional details of the compared methods briefly listed in the main paper.
CoOp (IJCV 2022)~\cite{zhou2022learning}  replaces hand-crafted context words with learnable continuous vectors to adapt a frozen vision--language model to downstream recognition tasks. MMP (CVPR 2023)~\cite{lee2023multimodal}  assigns missing-aware prompts to different modality-availability patterns while keeping the multimodal backbone frozen. MaPLe (CVPR 2023)~\cite{khattak2023maple}  learns coupled deep prompts in both the vision and language branches to jointly adapt their representation spaces. DePT (CVPR 2024)~\cite{zhang2024dept}  separates base-specific knowledge in a decoupled feature space to mitigate channel bias while preserving task-shared knowledge. DCP (NeurIPS 2024)~\cite{hu2024deep}  models inter-layer prompt dependencies, prompt--feature correlations, and complementary cross-modal semantics for recognition with missing modalities. SyP (ICCV 2025)~\cite{zhang2025synergistic}  combines static prompts with input-dependent dynamic prompts to accommodate varying missing-modality conditions. More recently, MoRA (ICLR 2026)~\cite{zhao2026mora}  combines modality-shared and modality-specific low-rank components to facilitate cross-modal knowledge transfer while retaining modality-specific flexibility.

\begin{table}[t]
\centering
\setlength{\tabcolsep}{6pt}
\renewcommand{\arraystretch}{0.8}
\resizebox{\columnwidth}{!}{%
\begin{tabular}{@{}l|c|cc|cc}
\toprule
Dataset & $\eta$ & Image & Text & $\rho_v$ & $\rho_t$ \\
\midrule

\multirow{9}{*}{\shortstack{\\ \\ \\ \\ \\ \\MM-IMDb\\(F1-Macro)}}
& \multirow{3}{*}{50\%}
& 100\% & 50\%  & 0.95 & 0.00 \\
& & 50\%  & 100\% & 0.00 & 0.85 \\
& & 75\%  & 75\%  & 0.75 & 0.90 \\
\cmidrule(lr){2-6}
& \multirow{3}{*}{70\%}
& 100\% & 30\%  & 0.95 & 0.00 \\
& & 30\%  & 100\% & 0.00 & 0.95 \\
& & 65\%  & 65\%  & 0.85 & 1.00 \\
\cmidrule(lr){2-6}
& \multirow{3}{*}{90\%}
& 100\% & 10\%  & 1.00 & 0.00 \\
& & 10\%  & 100\% & 0.00 & 0.60 \\
& & 55\%  & 55\%  & 0.90 & 0.75 \\
\midrule

\multirow{9}{*}{\shortstack{\\ \\ \\ \\ \\ \\Food-101\\(Accuracy)}}
& \multirow{3}{*}{50\%}
& 100\% & 50\%  & 0.20 & 0.00 \\
& & 50\%  & 100\% & 0.00 & 0.65 \\
& & 75\%  & 75\%  & 0.35 & 0.35 \\
\cmidrule(lr){2-6}
& \multirow{3}{*}{70\%}
& 100\% & 30\%  & 0.65 & 0.00 \\
& & 30\%  & 100\% & 0.00 & 0.75 \\
& & 65\%  & 65\%  & 0.65 & 0.05 \\
\cmidrule(lr){2-6}
& \multirow{3}{*}{90\%}
& 100\% & 10\%  & 0.35 & 0.00 \\
& & 10\%  & 100\% & 0.00 & 0.40 \\
& & 55\%  & 55\%  & 0.85 & 0.35 \\
\midrule

\multirow{9}{*}{\shortstack{\\ \\ \\ \\ \\ \\Hateful Memes\\(AUROC)}}
& \multirow{3}{*}{50\%}
& 100\% & 50\%  & 0.65 & 0.00 \\
& & 50\%  & 100\% & 0.00 & 0.45 \\
& & 75\%  & 75\%  & 1.00 & 0.50 \\
\cmidrule(lr){2-6}
& \multirow{3}{*}{70\%}
& 100\% & 30\%  & 0.55 & 0.00 \\
& & 30\%  & 100\% & 0.00 & 0.30 \\
& & 65\%  & 65\%  & 0.65 & 0.00 \\
\cmidrule(lr){2-6}
& \multirow{3}{*}{90\%}
& 100\% & 10\%  & 0.50 & 0.00 \\
& & 10\%  & 100\% & 0.00 & 1.00 \\
& & 55\%  & 55\%  & 0.60 & 0.65 \\
\bottomrule
\end{tabular}%
}
\caption{Validation-selected completion weights under different overall
missing ratios $\eta$. Image and Text denote
the retention ratios of the corresponding modalities. Here, $\rho_v$ is used for text-missing samples in
$\mathcal D^v$, whereas $\rho_t$ is used for image-missing
samples in $\mathcal D^t$.}
\vspace{-2pt}
\label{tab:final_inference_configurations}
\end{table}

\begin{table*}[!tb]
\centering
\setlength{\tabcolsep}{17pt}
\renewcommand{\arraystretch}{0.5}
\resizebox{\textwidth}{!}{%
\begin{tabular}{@{}l|cc|cccc@{\hspace{10pt}}}
\toprule
Dataset & Image & Text & MoRA & +C2MPB & +C2MPB+CMC & Full PaCoLA \\
\midrule
\multirow{3}{*}{\shortstack{\\ \\MM-IMDb}}
& 100\% & 30\%  & 52.56 & 52.57 & 53.24 & \textbf{53.56} \\
& 30\% & 100\% & 56.39 & 55.75 & 56.66 & \textbf{57.65} \\
& 65\% & 65\% & 52.97 & 53.40 & 54.03 & \textbf{55.38} \\
\midrule
\multirow{3}{*}{\shortstack{\\ \\Food-101}}
& 100\% & 30\%  & 80.85 & 81.22 & 81.76 & \textbf{81.77} \\
& 30\% & 100\% & 88.01 & 87.84 & 88.22 & \textbf{88.73} \\
& 65\% & 65\%  & 83.77 & 83.81 & 84.14 & \textbf{84.48} \\
\midrule
\multirow{3}{*}{\shortstack{\\ \\Hateful Memes}}
& 100\% & 30\%  & 69.43 & 70.70 & 68.93 & \textbf{70.88} \\
& 30\% & 100\% & 70.68 & 69.29 & 67.90 & \textbf{70.99} \\
& 65\% & 65\%  & 70.15 & 70.17 & 71.32 & \textbf{72.13} \\
\bottomrule
\end{tabular}%
}
\caption{Extended progressive ablation at $\eta=70\%$. The best result in each row
is highlighted in bold.}
\label{tab:supp_progressive_ablation}
\end{table*}

\begin{table*}[!tb]
\centering
\setlength{\tabcolsep}{17pt}
\renewcommand{\arraystretch}{0.5}
\resizebox{\textwidth}{!}{%
\begin{tabular}{@{}llrcccc@{}}
\toprule
Dataset & Subset & Samples & Main & Auxiliary & Final & Selected branch \\
\midrule
\multirow{5}{*}{\shortstack{\\ \\ \\ \\MM-IMDb}}
& Complete        & 4,849  & 62.67 & 62.67 & 62.67 & Global \\
& Image missing   & 5,633  & 51.33 & 54.05 & 54.05 & Global \\
& Text missing    & 5,638  & 45.19 & 48.50 & 48.52 & Global \\
& Overall missing & 11,271 & 48.95 & 51.56 & 51.58 & Global \\
& Overall         & 16,120 & 53.76 & 55.35 & \textbf{55.38} & Global \\
\midrule
\multirow{5}{*}{\shortstack{\\ \\ \\ \\Food-101}}
& Complete        & 6,815  & 93.32 & 93.32 & 93.32 & Global \\
& Image missing   & 7,950  & 85.62 & 85.45 & 85.70 & Global \\
& Text missing    & 7,951  & 74.92 & 75.26 & 75.68 & Global \\
& Overall missing & 15,901 & 80.27 & 80.35 & 80.69 & Global \\
& Overall         & 22,716 & 84.19 & 84.24 & \textbf{84.48} & Global \\
\midrule
\multirow{5}{*}{\shortstack{\\ \\ \\ \\Hateful Memes}}
& Complete        & 300   & 75.88 & 75.88 & 75.88 & Main \\
& Image missing   & 350   & 71.41 & 69.43 & 71.41 & Main \\
& Text missing    & 350   & 69.88 & 69.69 & 69.88 & Main \\
& Overall missing & 700   & 70.96 & 68.92 & 70.96 & Main \\
& Overall         & 1,000 & \textbf{72.13} & 70.92 & \textbf{72.13} & Main \\
\bottomrule
\end{tabular}%
}
\caption{Subset-wise performance under mixed missingness ($\eta=70\%$). Main and Auxiliary denote predictions from the original and pseudo-complete features, respectively. Global fuses these predictions, while Final is the validation-gated selection between Main and Global. The best result in each row is highlighted in bold.}
\label{tab:supp_subset_branch}
\end{table*}

\noindent\textbf{Prototype Bank Construction.}
C2MPB is constructed exclusively from modality-complete samples in the training set. We perform class-wise K-means on the normalized joint visual--textual features and use the shared cluster assignments to generate paired visual and textual prototypes. During training, the prototype bank is refreshed once per epoch using features extracted by an exponential moving average model with a decay rate of $0.999$. After the best checkpoint is selected, the bank is reconstructed from the training set and kept fixed throughout evaluation. Validation and test samples are never used to construct or update the prototype bank.

\noindent\textbf{Auxiliary Objective Implementation.}
CMC is applied to modality-complete samples during training by artificially masking the visual or textual modality. The predictions of the corresponding complete samples are detached and used as consistency targets for the two counterfactual missing cases. SSBD is imposed on the shared and modality-specific responses produced by all adapted attention projections. Both objectives are used only for training and do not alter the backbone architecture or introduce additional trainable parameters at inference. As shown in Table~\ref{tab:final_inference_configurations}, the completion weights $\rho_v$,$\rho_t$ are selected according to modality availability. In the text-missing and image-missing settings, only the weight associated with the missing modality is activated. In the mixed-missing setting, both weights may be activated, with their magnitudes varying across datasets and missing ratios. This demonstrates adaptive completion across different modality-availability settings.

\noindent\textbf{Hyperparameter Selection.}
The adapted projections, low-rank dimensions, number of prototypes $K$, number of retrieved prototypes $S$, and auxiliary loss weights $\lambda_{\mathrm{CMC}}$, $\lambda_{\mathrm{SSBD}}$ are determined using the validation set. Once selected, all configurations are fixed before testing, and the test set is used only for final evaluation. We use the same dataset splits, missing-modality masks, and evaluation protocols as the corresponding baselines to ensure a fair comparison.

\section{Additional Experiments and Analyses}
\label{sec:supp_additional_experiments}

This section provides an extended analysis of PaCoLA beyond the representative results reported in the main paper. We first extend the component ablations to all three missing-modality patterns at the $70\%$ missing ratio. We then analyze the Main, Auxiliary, Global, and validation-gated Final predictions; provide further analyses of the core components; and report robustness, computational cost, and qualitative results. All inference hyperparameters and the Main/Global selection are determined exclusively on the validation split and frozen before test evaluation.

\subsection{Extended Component Ablation}
\label{sec:supp_extended_ablation}

Table~\ref{tab:supp_progressive_ablation} extends the progressive ablation in the main paper from the mixed-missing setting to text-missing, image-missing, and mixed-missing settings. Full PaCoLA consistently outperforms the original MoRA baseline across all nine dataset-missing-pattern combinations, with improvements ranging from $0.31$ to $2.41$ points, and achieves the best result in every setting. The gains are particularly pronounced on MM-IMDb, reaching
$1.00$, $1.26$, and $2.41$ points under text-missing, image-missing, and mixed-missing settings, respectively. Although the intermediate progression is not strictly monotonic in every case, the complete system consistently improves upon MoRA. For example, on Hateful Memes, CMC benefits the mixed-missing setting but degrades both single-missing variants. The subsequent introduction of SSBD
recovers the lost performance, improving the text-missing and image-missing results from $68.93$ to $70.88$ and from $67.90$ to $70.99$, respectively. These results demonstrate the system-level complementarity of the three components, while also showing that their individual effects vary across datasets and modality-availability patterns.

\subsection{Branch and Fusion Analysis}
\label{sec:supp_branch_fusion}

In this supplement, Main denotes the original PaCoLA prediction, Auxiliary denotes the prediction from the pseudo-complete feature, and Global denotes the fusion output of Eq.~(16) in the main paper using the validation-selected weights $\rho_v$ and $\rho_t$. Final is the validation-gated selection between Main and Global. For each setting, the weights and branch are selected on validation and fixed for all test samples. Global is selected only if the lower bound of its $95\%$ paired-bootstrap validation-gain interval over Main is positive across $2{,}000$ resamples. Otherwise, Final uses Main. Table~1 in the main paper reports Final.

\begin{figure*}[!tb]
    \centering
    \includegraphics[width=\textwidth]{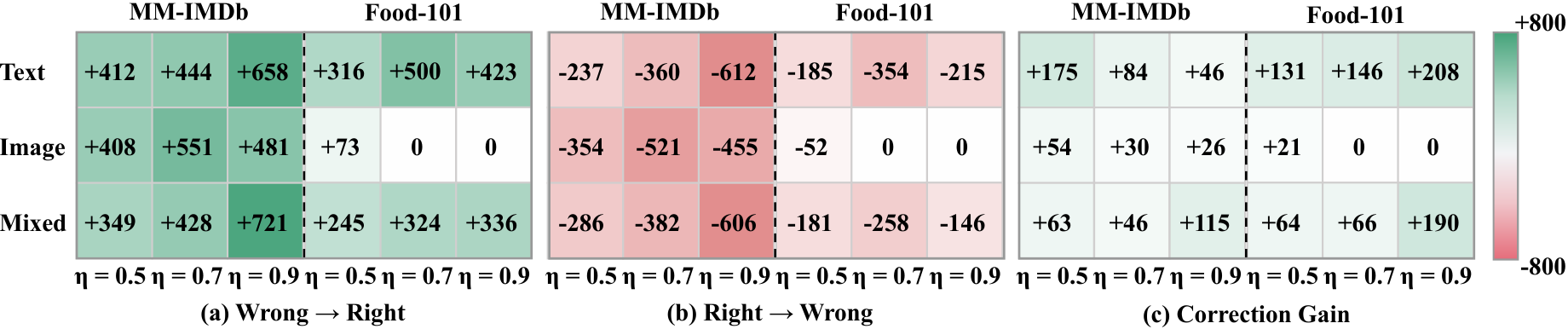}
    \caption{Absolute prediction transitions from Main to the validation-gated
    Final prediction: (a) wrong-to-right transitions, (b) right-to-wrong transitions
    (shown as negative values), and (c) correction gain.}
    \label{fig:sub_exp}
\end{figure*}

Table~\ref{tab:supp_subset_branch} compares Main, Auxiliary, and Final under the mixed-missing setting. CMC and SSBD optimize the adapted representations during training, so their benefits are retained by Main even when Global is not used. On Hateful Memes, these objectives improve Main from the MoRA baseline of $70.15$ to $72.13$. Auxiliary reaches $70.92$, which remains above MoRA but is $1.21$ points lower than the improved Main. Since fusion provides no reliable validation gain, Final selects Main rather than Global.

\begin{table}[!tb]
\centering
\setlength{\tabcolsep}{2pt}
\renewcommand{\arraystretch}{1}
\resizebox{\columnwidth}{!}{%
\begin{tabular}{l|lccc}
\toprule
Dataset & Completion  & Metric & Param. & Size (MiB) \\
\midrule
\multirow{5}{*}{MM-IMDb}
& Linear mapper & 52.76 & 525,312 & 2.00 \\
& MLP mapper & 52.65 & 1,050,624 & 4.01 \\
& Paired-instance & 52.04 & 0 & 37.30 \\
& Single-modality & 52.54 & 0 & 1.43 \\
& C2MPB & \textbf{53.40} & 0 & \textbf{0.72} \\
\midrule
\multirow{5}{*}{Food-101}
& Linear mapper & 82.97 & 525,312 & 2.00 \\
& MLP mapper & 83.32 & 1,050,624 & 4.01 \\
& Paired-instance & 83.45 & 0 & 71.75 \\
& Single-modality & 83.50 & 0 & 3.04 \\
& C2MPB & \textbf{83.81} & 0 & \textbf{1.58} \\
\midrule
\multirow{5}{*}{Hateful Memes}
& Linear mapper & 70.03 & 525,312 & 2.00 \\
& MLP mapper & 70.06 & 1,050,624 & 4.01 \\
& Paired-instance & 69.84 & 0 & 9.96 \\
& Single-modality & \textbf{70.17} & 0 & 0.98 \\
& C2MPB & \textbf{70.17} & 0 & \textbf{0.50} \\
\bottomrule
\end{tabular}%
}
\caption{Comparison of different modality completion operators under the mixed-missing setting with $\eta=70\%$.}
\vspace{-6pt}
\label{tab:supp_completion_operators}
\end{table}

As a complement to Fig.~3 (A) in the main paper, the correction ratio measures the one-sided potential of modality completion before final branch selection, namely
the proportion of incorrect main predictions corrected after completion. It therefore differs from both the overall metric gain and the actual transition from main prediction to final prediction. Figure~\ref{fig:sub_exp} further reports the absolute wrong-to-right and right-to-wrong transitions from Main to validation-gated Final. Across the displayed settings, wrong-to-right transitions consistently outnumber right-to-wrong transitions. The gains are larger under severe text-missing or mixed-missing settings, while image-missing settings show smaller changes. Hateful Memes and some Food-101 settings are omitted because Final retains Main in these cases, resulting in no prediction transitions. Its improvement over MoRA is instead realized through the PaCoLA-trained Main representation.

\subsection{Further Analysis of Core Components}
\label{sec:core_components}

\noindent\textbf{C2MPB: Completion Operator Comparison.} We compare C2MPB with four alternative completion operators under the same MoRA backbone and evaluation protocol. The linear and MLP mappers learn global cross-modal transformations from the available-modality feature to the missing modality, and therefore introduce additional trainable parameters. The paired-instance method stores all complete-sample feature pairs. Given an available feature, it retrieves its nearest neighbors and aggregates their paired features from the missing modality. Although parameter-free, its storage scales with the number of complete samples. Single-modality clustering instead
constructs the two prototype banks independently and performs cross-modal retrieval in the shared feature space, without explicitly preserving the visual-textual correspondence of complete samples. C2MPB clusters complete
feature pairs into compact paired prototypes and retrieves the missing-side prototypes using similarities computed on the available side. Both clustering and retrieval are nonparametric, so C2MPB introduces no trainable parameters.

As shown in Table~\ref{tab:supp_completion_operators}, C2MPB outperforms the strongest alternative by 0.64 and 0.31 points on MM-IMDb and Food-101, respectively, and matches the best result on Hateful Memes. It requires only 0.50--1.58 MiB of storage, compared with 9.96--71.75 MiB for the
paired-instance memory. These results indicate that preserving cross-modal correspondence at the prototype level provides a favorable trade-off between effectiveness and efficiency: C2MPB retains the complementary information of paired examples while suppressing instance-level redundancy, without
introducing an additional learnable global mapper. Furthermore, within the full PaCoLA framework with both CMC and SSBD, replacing single-modality clustering with C2MPB yields gains of 1.26, 0.92, and 1.72 points on MM-IMDb, Food-101, and Hateful Memes, respectively.

\noindent\textbf{CMC: Ablation of Calibration Supervision and Teacher Detachment.} To analyze the internal design of CMC within the full PaCoLA framework, we keep C2MPB and SSBD unchanged and vary only the supervision signals and teacher-detachment operation used by CMC. Table~\ref{tab:supp_cmc_obj} compares prediction consistency alone, ground-truth supervision alone, their combination, and the corresponding variant without teacher detachment. The combined objective achieves the best performance on all three datasets. The improvement is particularly pronounced on Hateful Memes, where it improves performance by 2.36 AUROC points, demonstrating that prediction consistency and label supervision provide complementary guidance for recovering complex cross-modal semantics. Moreover, removing teacher detachment consistently decreases performance by 1.05, 0.23, and 3.36 points across the three datasets. These results suggest that updating the complete-modality prediction together with the counterfactual predictions weakens its role as a stable calibration reference during optimization.

\begin{table}[!tb]
\centering
\setlength{\tabcolsep}{3pt}
\renewcommand{\arraystretch}{1.05}
\resizebox{\columnwidth}{!}{%
\begin{tabular}{lcccc}
\toprule
Dataset & KL only & Label only & KL+label & No detach \\
\midrule
MM-IMDb & 55.17 & 55.15 & \textbf{55.38} & 54.33 \\
Food-101 & 84.46 & 84.44 & \textbf{84.48} & 84.25 \\
Hateful Memes & 68.71 & 69.77 & \textbf{72.13} & 68.77 \\
\bottomrule
\end{tabular}%
}
\caption{CMC objective decomposition within the full PaCoLA under the mixed-missing setting with $\eta=70\%$.}
\label{tab:supp_cmc_obj}
\end{table}

\begin{table}[!tb]
\centering
\setlength{\tabcolsep}{10pt}
\renewcommand{\arraystretch}{1}
\resizebox{\columnwidth}{!}{%
\begin{tabular}{@{}lccc@{}}
\toprule
Dataset
& Standard
& LOO
& Own Top-$S$\\
\midrule
MM-IMDb
& 55.3752
& 55.3731
& 82.34\%\\

Food-101
& 84.4779
& 84.4735
& 99.32\% \\

Hateful Memes
& 72.1274
& 72.0062
& 74.74\% \\
\bottomrule
\end{tabular}%
}
\caption{CMC self-inclusion analysis under the mixed missingness with $\eta=70\%$.}
\vspace{-4pt}
\label{tab:cmc_loo}
\end{table}

\noindent\textbf{CMC: Self-Inclusion Analysis.} To investigate whether CMC relies on retrieving prototypes containing the query itself, we compare standard prototype construction with a leave-one-out (LOO) variant, where each query is excluded from the construction of its corresponding retrieval prototypes. Table~\ref{tab:cmc_loo} reports the performance of both settings, together with Own Top-$S$, which measures the proportion of queries whose own contributions are included in standard Top-$S$ retrieval. The results show relatively high self-inclusion rates across all three datasets, particularly on Food-101 (99.32\%). Nevertheless, excluding query contributions leads to negligible performance drops of 0.0021, 0.0044, and 0.1212 points on MM-IMDb, Food-101, and Hateful Memes, respectively. This indicates that the performance of CMC is not substantially dependent on self-inclusion, even when such contributions frequently occur during retrieval. The consistent results under LOO further support the robustness of the proposed calibration mechanism.

\noindent\textbf{SSBD: Training Objectives and Semantic Reliability Weighting.} Table~\ref{tab:supp_ssbd_obj} evaluates SSBD's two objectives and reliability-weighting strategy. Jointly applying $\mathcal{L}_{\mathrm{sc}}$ and $\mathcal{L}_{\mathrm{sep}}$ consistently outperforms either objective alone. Compared with the stronger individual objective, the full configuration improves performance by 0.54, 0.73, and 0.50 points on MM-IMDb, Food-101, and Hateful Memes, respectively. This indicates that organizing shared responses toward category-consistent representations while reducing their directional overlap with modality-specific responses provides a more effective constraint for SSBD. Replacing reliability weighting with uniform weighting further decreases performance by 0.66, 0.84, and 0.36 points, respectively. Weighting missing-modality samples according to the semantic reliability derived from
C2MPB retrieval similarities assigns greater influence to samples that are better aligned with their retrieved paired prototypes, whose counterparts are therefore more credible for shared-semantic recovery. This weighting provides SSBD with more reliable training signals while limiting the influence of weakly matched prototype completion.

\begin{table}[!tb]
\centering
\setlength{\tabcolsep}{9.5pt}
\renewcommand{\arraystretch}{1}
\resizebox{\columnwidth}{!}{%
\begin{tabular}{@{}lcccc@{}}
\toprule
Dataset & $\mathcal{L}_{sc}$ & $\mathcal{L}_{sep}$ &
Both & Uniform \\
\midrule
MM-IMDb & 54.84 & 54.69 & \textbf{55.38} & 54.72 \\
Food-101 & 83.75 & 83.53 & \textbf{84.48} & 83.64 \\
Hateful Memes & 71.63 & 71.47 & \textbf{72.13} & 71.77 \\
\bottomrule
\end{tabular}%
}
\caption{SSBD component and reliability ablation under the mixed-missing setting with $\eta=70\%$.}
\label{tab:supp_ssbd_obj}
\end{table}

\begin{table}[!tb]
\centering
\setlength{\tabcolsep}{7pt}
\renewcommand{\arraystretch}{1.0}
\resizebox{\columnwidth}{!}{%
\begin{tabular}{@{}llcccc}
\toprule
Mod. & SSBD & Rank & Var. & Near-zero & CKA$\downarrow$ \\
\midrule
Vision & w/o & 7.585 & 56.506 & 0 & 0.2095 \\
Vision & w/  & 7.586 & 53.542 & 0 & \textbf{0.1793} \\
Text   & w/o & 6.504 & 90.614 & 0 & 0.3066 \\
Text   & w/  & 6.493 & 89.724 & 0 & \textbf{0.2630} \\
\bottomrule
\end{tabular}%
}
\caption{SSBD representation diagnostics on MM-IMDb under mixed-missing setting with $\eta=70\%$. Rank, variance, and zero dimensions assess
shared-response collapse, while CKA measures shared--specific redundancy
($\downarrow$).}
\vspace{-4pt}
\label{tab:supp_ssbd_collapse}
\end{table}

\noindent\textbf{SSBD: Response Diagnostics.}
Table~\ref{tab:supp_ssbd_collapse} examines whether the reduced
shared-specific overlap produced by SSBD can be attributed to a trivial collapse of the shared responses. Effective rank (Rank) measures the dimensional diversity retained by the shared representation, response variance (Var.) reflects its variation across samples, and the near-zero ratio (Near-zero) detects whether the shared branch is suppressed toward zero. Linear CKA measures the representation similarity between the modality-shared and modality-specific responses, a lower value indicating less linear redundancy.

On MM-IMDb, applying SSBD leaves the shared effective rank nearly unchanged from 7.585 to 7.586 for vision and from 6.504 to 6.493 for text. The response variance remains substantial, and neither modality produces near-zero responses. Meanwhile, shared--specific CKA decreases from 0.2095 to 0.1793 for vision and from 0.3066 to 0.2630 for text, corresponding to relative reductions of 14.42$\%$ and 14.22$\%$, respectively. These results indicate that SSBD reduces the linear redundancy between modality-shared and modality-specific responses while preserving the dimensional diversity and nontrivial variation of the shared representation. The reduced overlap is therefore not explained by suppressing or collapsing the shared branch.
\begin{figure}[!t]
	\centering
	\includegraphics[width=\linewidth]{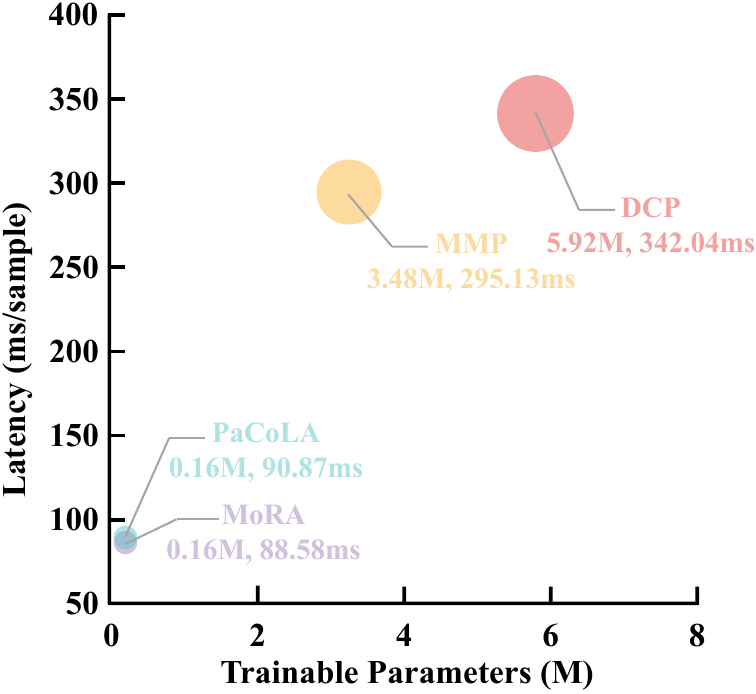}
    \caption{Comparison of trainable parameters and per-sample inference latency on Food-101 under the mixed-missing setting with $\eta=70\%$.}
    \label{fig:supp_efficiency}
\end{figure}

\begin{table}[!tb]
\centering
\small
\setlength{\tabcolsep}{3pt}
\renewcommand{\arraystretch}{1.0}
\resizebox{\columnwidth}{!}{%
\begin{tabular}{l|l|ccccc}
\toprule
Dataset & Weight & $\times0$ & $\times0.5$ & $\times1$ & $\times1.5$ & $\times2$ \\
\midrule
\multirow{2}{*}{MM-IMDb} & $\lambda_{\mathrm{CMC}}$
& 55.11 & 54.60 & 55.38 & 55.77 & 55.83 \\
 & $\lambda_{\mathrm{SSBD}}$
& 54.03 & 55.18 & 55.38 & 55.26 & 55.20 \\
\midrule
\multirow{2}{*}{Food-101} & $\lambda_{\mathrm{CMC}}$
& 84.32 & 84.25 & 84.48 & 84.75 & 84.39 \\
& $\lambda_{\mathrm{SSBD}}$
& 84.14 & 84.64 & 84.48 & 84.63 & 84.65 \\
\midrule
\multirow{2}{*}{Hateful Memes} & $\lambda_{\mathrm{CMC}}$
& 70.32 & 69.86 & 72.13 & 69.90 & 70.41 \\
 & $\lambda_{\mathrm{SSBD}}$
& 71.32 & 70.57 & 72.13 & 71.34 & 69.70 \\
\bottomrule
\end{tabular}%
}\caption{Sensitivity to the CMC and SSBD loss weights.
All entries are validation-gated final metrics.}
\label{tab:supp_loss_sensitivity}
\end{table}

\subsection{Robustness and Hyperparameter Sensitivity}

\noindent\textbf{Loss-Weight Sensitivity.}
Table~\ref{tab:supp_loss_sensitivity} varies one loss weight at a time while keeping all other settings fixed,
where $\times1$ denotes the default configuration. Removing either loss
consistently reduces performance relative to the default, with particularly
clear decreases when removing SSBD on MM-IMDb or CMC on Hateful Memes.
MM-IMDb and Food-101 remain competitive under nonzero alternative weights,
achieving their best results of $55.83$ at
$\lambda_{\mathrm{CMC}}\times2$ and $84.75$ at
$\lambda_{\mathrm{CMC}}\times1.5$, respectively. In contrast, Hateful Memes
is more sensitive to both loss weights, and the default configuration achieves
the best result of $72.13$ in both comparisons. Overall, PaCoLA tolerates
moderate weight variations on MM-IMDb and Food-101, whereas balanced CMC and
SSBD supervision is more important for Hateful Memes.

\noindent\textbf{Random-seed Stability.}
Table~\ref{tab:supp_seed} reports a three-seed comparison between MoRA and PaCoLA using CLIP ViT-B/32 under mixed missingness with $\eta=70\%$, using random seeds $\{42,43,44\}$. PaCoLA consistently outperforms MoRA, achieving gains of 1.80, 1.23, and 1.75 points on MM-IMDb, Food-101, and Hateful Memes, respectively. These gains are consistently observed across all three matched seeds, demonstrating that PaCoLA's effectiveness is not specific to a particular backbone or driven by a single favorable run. Table~\ref{tab:multi_run_results} further extends the comparison to all 27 missing-modality settings using CLIP ViT-B/16.

\subsection{Efficiency and Resource Cost}
\label{sec:supp_efficiency}

As shown in Fig.~\ref{fig:supp_efficiency}, PaCoLA preserves the
parameter efficiency of MoRA while introducing only a marginal inference
overhead. PaCoLA uses the same number of trainable parameters as MoRA
($0.16$M), but increases the per-sample latency by only $2.29$ ms
($88.58$ ms vs.\ $90.87$ ms), corresponding to a relative overhead of
approximately $2.59\%$. In contrast, MMP and DCP require substantially more trainable parameters and incur substantially higher inference latency. Although PaCoLA incurs additional training-time overhead for prototype
bank reconstruction, our measurements show that, under mixed missingness
with $\eta=70\%$, EMA feature extraction and class-wise clustering take
an average of 139, 122, and 35 seconds per epoch on MM-IMDb, Food-101,
and Hateful Memes, respectively, indicating a modest time cost. Together with the consistent
performance improvements, these results
show that PaCoLA improves incomplete-modality recognition without increasing the trainable parameter count and with only a minor latency cost and modest prototype bank reconstruction overhead.

\begin{figure}[!tb]
	\centering
	\includegraphics[width=\linewidth]{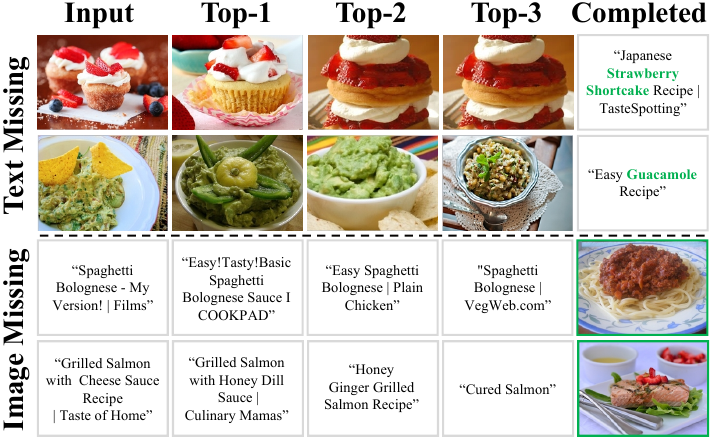}
    \caption{Qualitative visualization of C2MPB retrieval and completion on Food-101 under the mixed-missing setting with $\eta=70\%$. Retrieved prototypes and completed representations are displayed using their nearest complete-modality training samples in the corresponding modalities.}
    \label{fig:supp_c2mpb_vis}
\end{figure}

\begin{table}[!tb]
\centering
\setlength{\tabcolsep}{2pt}
\renewcommand{\arraystretch}{1.08}
\resizebox{\columnwidth}{!}{%
\begin{tabular}{l|l|cccc}
\toprule
Method & Dataset & Run 1 & Run 2 & Run 3 & Mean $\pm$ Std \\
\midrule

\multirow{3}{*}{MoRA}
& MM-IMDb
& 51.21 & 51.01 & 50.36 & 50.86 $\pm$ 0.44 \\

& Food-101
& 80.99 & 80.95 & 80.93 & 80.96 $\pm$ 0.03 \\

& Hateful Memes
& 68.98 & 69.35 & 69.94 & 69.42 $\pm$ 0.48 \\

\midrule

\multirow{3}{*}{PaCoLA}
& MM-IMDb
& 52.36 & 52.35 & 53.27 & \textbf{52.66 $\pm$ 0.53}\\

& Food-101
& 82.14 & 82.38 & 82.05 & \textbf{82.19 $\pm$ 0.17}\\

& Hateful Memes
& 70.76 & 70.98 & 71.77 & \textbf{71.17 $\pm$ 0.53} \\

\bottomrule
\end{tabular}%
}
\caption{Three-seed comparison (seeds 42, 43, and 44) between MoRA and PaCoLA using CLIP ViT-B/32 under the mixed missingness with $\eta=70\%$.}
\label{tab:supp_seed}
\end{table}

\newcommand{\FullRule}{\hhline{-|-|-|-|----|----}}
\newcommand{\GroupRule}{\hhline{~|~|~|~|----|----}}
\newcommand{\PartialRule}{\hhline{~|-|-|-|----|----}}

\begin{table*}[t]
\centering
\small
\setlength{\tabcolsep}{4.5pt}
\renewcommand{\arraystretch}{1.15}
\setlength{\arrayrulewidth}{0.45pt}
\arrayrulecolor{black}

\resizebox{\textwidth}{!}{%
\begin{tabular}{
l|c|c|c|ccc>{\columncolor{meanbg}}c|ccc>{\columncolor{meanbg}}c
}

\FullRule
\multirow{2}{*}{Dataset}
& \multirow{2}{*}{$\eta$}
& \multirow{2}{*}{Image}
& \multirow{2}{*}{Text}
& \multicolumn{4}{c|}{MoRA}
& \multicolumn{4}{c}{PaCoLA} \\
\GroupRule
& & & &
Run 1 & Run 2 & Run 3 & Mean $\pm$ Std
& Run 1 & Run 2 & Run 3 & Mean $\pm$ Std \\
\FullRule

\multirow{9}{*}{\shortstack[l]{\\ \\ \\MM-IMDb\\(Macro-F1)}}
& \multirow{3}{*}{50\%}
& 100\% & 50\%
& 53.04 & 53.73 & 52.40 & 53.05 $\pm$ 0.66
& 56.74 & 56.14 & 56.03$^{\dagger}$ & \textbf{56.30 $\pm$ 0.38} \\
& & 50\% & 100\%
& 57.93 & 56.60 & 57.27 & 57.27 $\pm$ 0.67
& 58.17 & 57.81 & 58.62$^{\dagger}$ & \textbf{58.20 $\pm$ 0.41} \\
& & 75\% & 75\%
& 55.47 & 55.47 & 54.35 & 55.10 $\pm$ 0.65
& 57.62 & 56.90 & 57.43$^{\dagger}$ & \textbf{57.32 $\pm$ 0.37} \\
\PartialRule

& \multirow{3}{*}{70\%}
& 100\% & 30\%
& 51.40 & 52.06 & 49.16 & 50.87 $\pm$ 1.52
& 53.41 & 53.49 & 53.56$^{\dagger}$ & \textbf{53.49 $\pm$ 0.08} \\
& & 30\% & 100\%
& 56.48 & 55.48 & 55.88 & 55.95 $\pm$ 0.50
& 57.91 & 57.42 & 57.65$^{\dagger}$ & \textbf{57.66 $\pm$ 0.25} \\
& & 65\% & 65\%
& 52.39 & 52.73 & 52.74 & 52.62 $\pm$ 0.20
& 54.34 & 54.44 & 55.38$^{\dagger}$ & \textbf{54.72 $\pm$ 0.57} \\
\PartialRule

& \multirow{3}{*}{90\%}
& 100\% & 10\%
& 49.16 & 49.59 & 49.51 & 49.42 $\pm$ 0.23
& 52.68 & 51.95 & 52.70$^{\dagger}$ & \textbf{52.44 $\pm$ 0.43} \\
& & 10\% & 100\%
& 54.96 & 54.19 & 55.04 & 54.73 $\pm$ 0.47
& 55.49 & 55.21 & 55.51$^{\dagger}$ & \textbf{55.40 $\pm$ 0.17} \\
& & 55\% & 55\%
& 51.56 & 51.30 & 51.26 & 51.37 $\pm$ 0.17
& 52.76 & 53.61 & 53.56$^{\dagger}$ & \textbf{53.31 $\pm$ 0.48} \\

\FullRule

\multirow{9}{*}{\shortstack[l]{\\ \\ \\Food-101\\(Accuracy)}}
& \multirow{3}{*}{50\%}
& 100\% & 50\%
& 83.64 & 83.44 & 83.43 & 83.50 $\pm$ 0.12
& 84.79$^{\dagger}$ & 84.87 & 84.92 & \textbf{84.86 $\pm$ 0.07} \\
& & 50\% & 100\%
& 88.42 & 89.06 & 89.18 & 88.89 $\pm$ 0.41
& 89.78$^{\dagger}$ & 89.67 & 89.61 & \textbf{89.69 $\pm$ 0.09} \\
& & 75\% & 75\%
& 85.88 & 85.64 & 85.22 & 85.58 $\pm$ 0.33
& 86.94$^{\dagger}$ & 86.91 & 86.98 & \textbf{86.94 $\pm$ 0.04} \\
\PartialRule

& \multirow{3}{*}{70\%}
& 100\% & 30\%
& 79.90 & 80.58 & 79.46 & 79.98 $\pm$ 0.56
& 81.77$^{\dagger}$ & 81.60 & 81.58 & \textbf{81.65 $\pm$ 0.10} \\
& & 30\% & 100\%
& 87.81 & 87.68 & 87.67 & 87.72 $\pm$ 0.08
& 88.73$^{\dagger}$ & 88.69 & 88.85 & \textbf{88.76 $\pm$ 0.08} \\
& & 65\% & 65\%
& 83.10 & 83.11 & 83.41 & 83.21 $\pm$ 0.18
& 84.48$^{\dagger}$ & 84.34 & 84.39 & \textbf{84.40 $\pm$ 0.07} \\
\PartialRule

& \multirow{3}{*}{90\%}
& 100\% & 10\%
& 76.80 & 77.11 & 76.95 & 76.96 $\pm$ 0.16
& 78.57$^{\dagger}$ & 78.47 & 78.70 & \textbf{78.58 $\pm$ 0.12} \\
& & 10\% & 100\%
& 86.67 & 86.63 & 86.64 & 86.65 $\pm$ 0.02
& 86.83$^{\dagger}$ & 86.90 & 86.88 & \textbf{86.87 $\pm$ 0.04} \\
& & 55\% & 55\%
& 80.72 & 80.34 & 80.54 & 80.53 $\pm$ 0.19
& 81.83$^{\dagger}$ & 81.54 & 81.80 & \textbf{81.72 $\pm$ 0.16} \\

\FullRule

\multirow{9}{*}{\shortstack[l]{\\ \\ \\Hateful Memes\\(AUROC)}}
& \multirow{3}{*}{50\%}
& 100\% & 50\%
& 71.15 & 70.11 & 71.37 & 70.88 $\pm$ 0.67
& 70.74 & 71.98 & 72.28$^{\dagger}$ & \textbf{71.67 $\pm$ 0.82} \\
& & 50\% & 100\%
& 69.86 & 70.25 & 70.16 & 70.09 $\pm$ 0.21
& 71.13 & 71.83 & 71.95$^{\dagger}$ & \textbf{71.64 $\pm$ 0.44} \\
& & 75\% & 75\%
& 70.08 & 68.77 & 69.75 & 69.53 $\pm$ 0.68
& 69.53 & 69.78 & 69.88$^{\dagger}$ & \textbf{69.73 $\pm$ 0.18} \\
\PartialRule

& \multirow{3}{*}{70\%}
& 100\% & 30\%
& 68.88 & 68.07 & 65.94 & 67.63 $\pm$ 1.52
& 70.54 & 70.24 & 70.88$^{\dagger}$ & \textbf{70.55 $\pm$ 0.32} \\
& & 30\% & 100\%
& 69.87 & 69.58 & 69.60 & 69.68 $\pm$ 0.16
& 70.64 & 70.70 & 70.99$^{\dagger}$ & \textbf{70.78 $\pm$ 0.19} \\
& & 65\% & 65\%
& 70.75 & 69.06 & 70.74 & 70.18 $\pm$ 0.97
& 70.87 & 70.59 & 72.13$^{\dagger}$ & \textbf{71.20 $\pm$ 0.82} \\
\PartialRule

& \multirow{3}{*}{90\%}
& 100\% & 10\%
& 66.68 & 67.33 & 68.28 & 67.43 $\pm$ 0.80
& 69.44 & 68.97 & 69.84$^{\dagger}$ & \textbf{69.42 $\pm$ 0.44} \\
& & 10\% & 100\%
& 68.73 & 68.48 & 68.70 & 68.64 $\pm$ 0.14
& 69.13 & 69.66 & 69.76$^{\dagger}$ & \textbf{69.52 $\pm$ 0.34} \\
& & 55\% & 55\%
& 66.81 & 67.57 & 67.38 & 67.25 $\pm$ 0.39
& 68.98 & 69.05 & 69.12$^{\dagger}$ & \textbf{69.05 $\pm$ 0.07} \\

\FullRule

\end{tabular}%
}

\caption{
\textbf{Multi-run comparison between MoRA and PaCoLA under different missing-modality settings.}
Image and Text denote the corresponding modality-retention ratios.
Mean and standard deviation are calculated over three random seeds (42, 43, and 44).
The results marked with $^{\dagger}$ are the corresponding single-run results reported in the main paper.
}
\label{tab:multi_run_results}
\end{table*}

\subsection{Qualitative Analyses}
\label{sec:supp_qualitative}

\noindent\textbf{Cross-Modal Prototype Retrieval and Completion.}
Figure~\ref{fig:supp_c2mpb_vis} visualizes C2MPB on Food-101 under
mixed-missing setting with $\eta=70\%$. Since prototypes and completed
representations are feature vectors, we display each using its nearest
complete training sample in the corresponding modality. For text-missing samples, the available image retrieves the Top-$S$ visual prototypes, whose paired textual prototypes are aggregated to recover the missing text; the reverse process is applied to image-missing samples. Across both cases, the retrieved samples remain semantically related to the inputs, while the completed samples are consistent with the target dish categories. This demonstrates that C2MPB can exploit paired cross-modal correspondences to recover category-consistent missing semantics.

\begin{figure*}[!tb]
    \centering
    \includegraphics[width=0.93\textwidth]{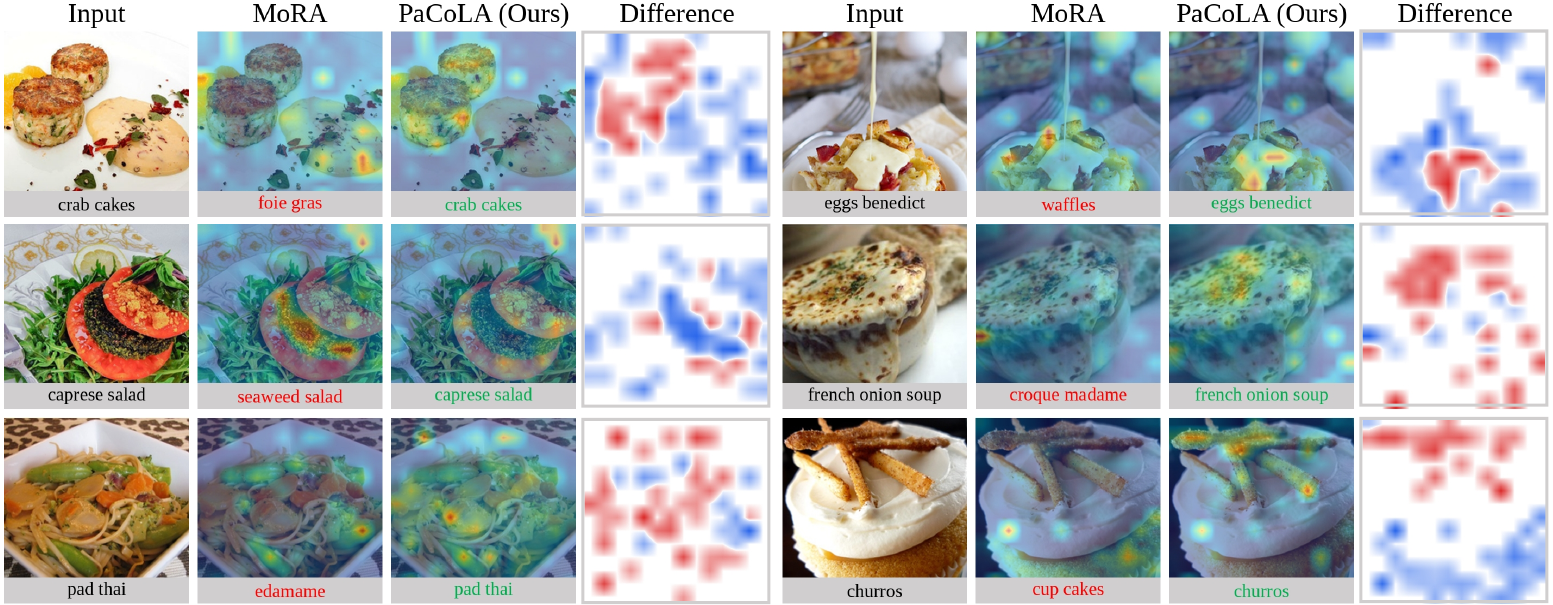}
    \vspace{-3pt}
    \caption{Qualitative comparison on challenging Food-101 samples under mixed-missing setting with $\eta=50\%$.}
    \vspace{-3pt}
    \label{fig:food101_eta50_vis}
\end{figure*}

\begin{figure*}[!tb]
    \centering
    \includegraphics[width=0.93\textwidth]{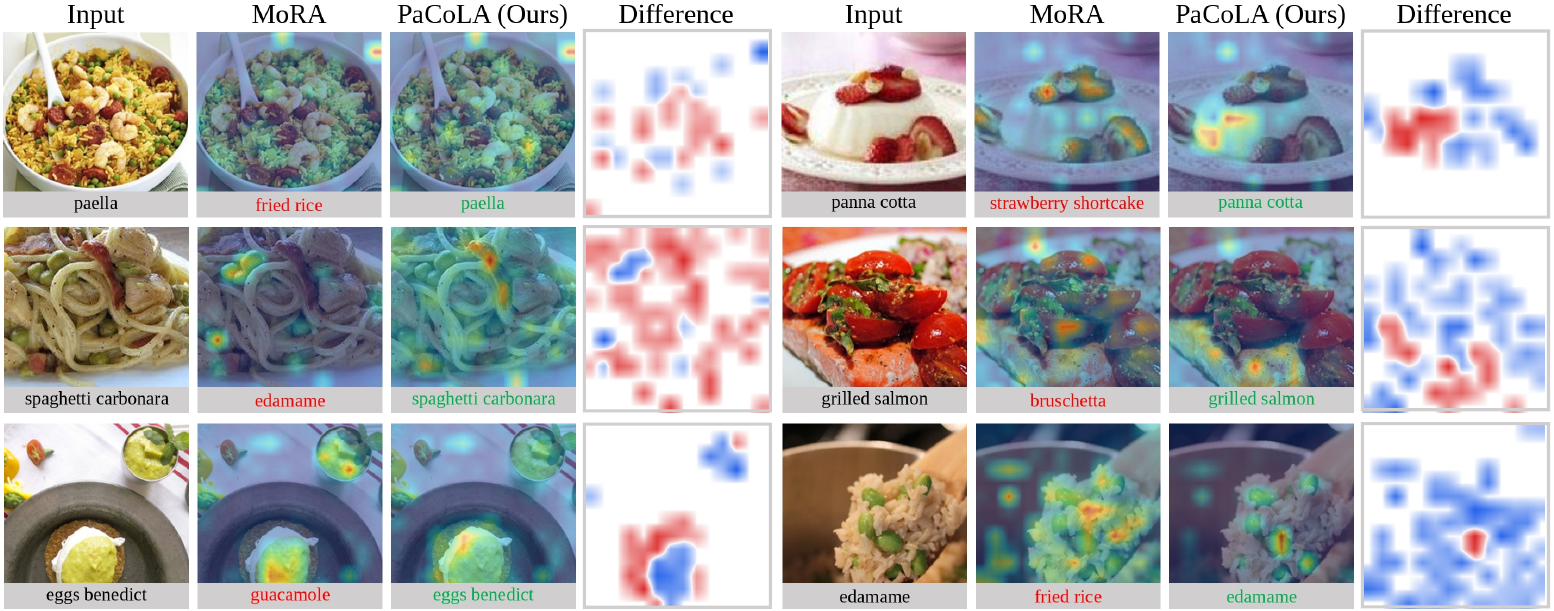}
    \vspace{-3pt}
    \caption{Qualitative comparison on challenging Food-101 samples under mixed-missing setting with $\eta=70\%$.}
    \vspace{-3pt}
    \label{fig:food101_eta70_vis}
\end{figure*}

\begin{figure*}[!tb]
    \centering
    \includegraphics[width=0.93\textwidth]{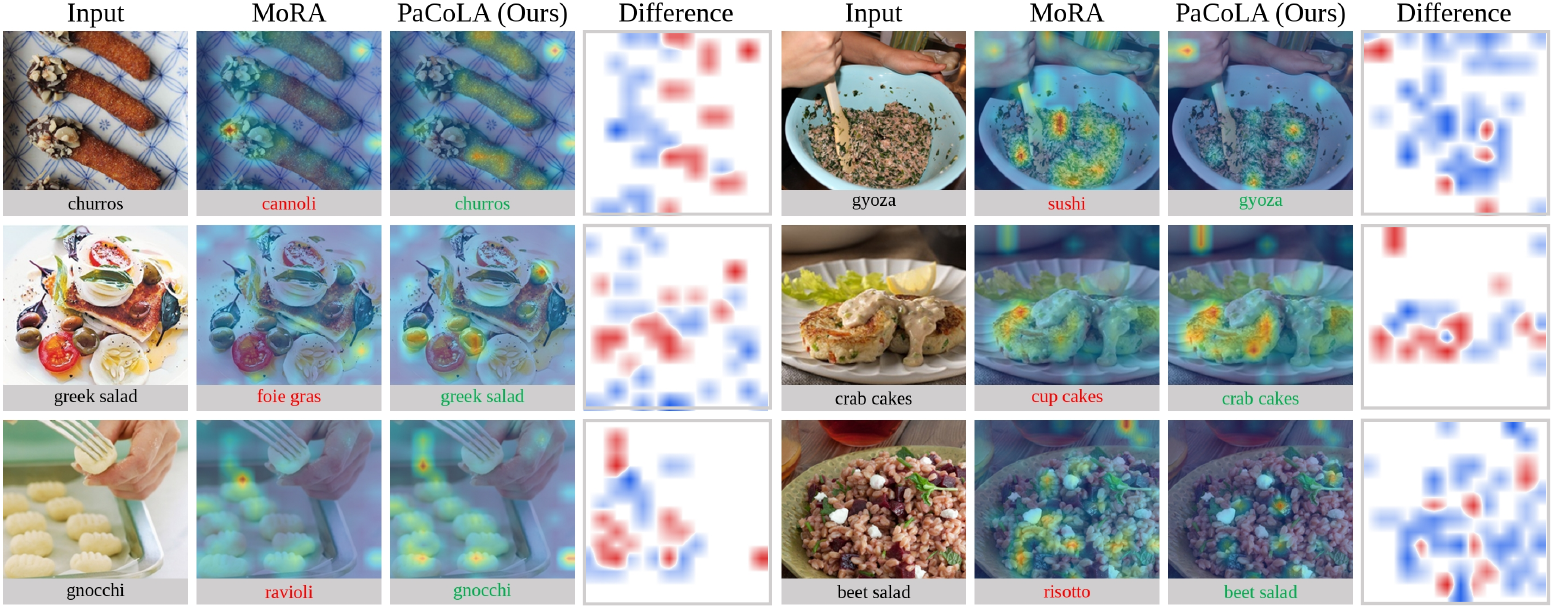}
    \vspace{-3pt}
    \caption{Qualitative comparison on challenging Food-101 samples under mixed-missing setting with $\eta=90\%$.}
    \vspace{-6pt}
    \label{fig:food101_eta90_vis}
\end{figure*}

\noindent\textbf{Discriminative Response Visualization.}
Figures~\ref{fig:food101_eta50_vis}--\ref{fig:food101_eta90_vis}
present challenging Food-101 samples under mixed-missing settings with
$\eta\in\{50\%,70\%,90\%\}$. The spatial difference maps visualize the relative activations of MoRA and PaCoLA, where red and blue indicate regions more strongly activated by MoRA and PaCoLA, respectively. MoRA is frequently confused by visually similar categories that share ingredients, shapes, or presentation styles, such as crab cakes versus foie gras and paella versus fried rice. In contrast, PaCoLA correctly recognizes all displayed samples by producing more category-relevant responses over the discriminative food regions. This behavior remains evident as the missing rate increases 
from $50\%$ to $90\%$, indicating that PaCoLA can recover more discriminative semantics and maintain robust recognition under severe missing-modality conditions.

\section{Generative AI Use Statement}

Generative AI tools were used during manuscript preparation to assist with initial drafting, language refinement, and improvements in clarity and readability, including clearer explanations and smoother section transitions. All AI-assisted outputs were carefully reviewed, verified, and revised by the authors to ensure their accuracy and consistency with the underlying research. Generative AI did not replace the authors' scientific judgment or decision-making at any stage. The authors assume full responsibility for the entire manuscript.

\end{document}